\documentclass[lettersize,journal]{IEEEtran}
\usepackage{amsmath,amsfonts}
\usepackage{algorithmic}
\usepackage{algorithm}
\usepackage{array}
\usepackage[caption=false,font=normalsize,labelfont=sf,textfont=sf]{subfig}
\usepackage{textcomp}
\usepackage{stfloats}
\usepackage{url}
\usepackage{verbatim}
\usepackage{graphicx}
\usepackage{cite}
\usepackage{graphicx}
\usepackage{enumitem}
\usepackage{multirow}
\usepackage{booktabs}
\usepackage[colorlinks=true,
            linkcolor=blue,
            citecolor=blue,
            urlcolor=blue]{hyperref}

\usepackage{array}
\usepackage{multirow}
\usepackage{colortbl}
\usepackage[table]{xcolor}
\usepackage{textcomp}

\definecolor{accbg}{RGB}{235,243,253}
\definecolor{srbg}{RGB}{255,243,236}
\definecolor{acchead}{RGB}{211,229,249}
\definecolor{srhead}{RGB}{250,225,210}
\definecolor{fcdlbg}{RGB}{238,242,247}
\newcolumntype{G}{>{\columncolor{accbg}}c}
\newcolumntype{H}{>{\columncolor{srbg}}c}

\newcommand{\AccHead}{\cellcolor{acchead}Acc@50$\uparrow$}
\newcommand{\SRHead}[1]{\cellcolor{srhead}$\mathrm{SR}_{#1}\downarrow$}

\begin{document}
\title{Are Cross-View Object Geo-Localization Models Really Grounding the Target?}

\author{Bo Lv, Qingwang Zhang, Le Wu, Guoqi Wang, Xiaohan Zhang, Yingying Zhu*
\thanks{This paper was produced by the IEEE Publication Technology Group. They are in Piscataway, NJ.}
\thanks{Manuscript received April 19, 2021; revised August 16, 2021.}}

\markboth{Journal of \LaTeX\ Class Files,~Vol.~14, No.~8, August~2021}%
{Shell \MakeLowercase{\textit{et al.}}: A Sample Article Using IEEEtran.cls for IEEE Journals}

\IEEEpubid{0000--0000/00\$00.00~\copyright~2021 IEEE}

\maketitle

\begin{abstract}
Cross-view object geo-localization (CVOGL) aims to locate a target in a satellite reference image, as specified by a point prompt in a ground- or drone-view query image. Despite significant advances in localization accuracy, whether correct predictions genuinely rely on the target defining information required by the task remains insufficiently investigated. By definition, CVOGL requires models to integrate visual information from the query image with the point prompt to establish correspondence between the specified target and its counterpart in the satellite reference image. Surprisingly, we find that models can still correctly localize the original target on a substantial subset of originally correct samples, even when the query image, the point prompt, or both are deprived of their original target-defining information through constant-value replacement or mismatched inputs. This phenomenon suggests a discrepancy between localization correctness and the input dependencies required by the task, which we refer to as task-level reasoning shortcuts. To systematically investigate this issue, we first formally characterize task-level reasoning shortcuts from the perspective of the task definition. We then establish an input intervention framework, including the standardized one diagnostic protocol, and introduce the Shortcut Retention Rate (SR) to categorize and quantify shortcut behaviors associated with different types of target-defining information. Evaluations of representative methods on four benchmark datasets (CVOGL, CMA-Loc, VIGOR-Building, and CMLocation) confirm the existence of task-level reasoning shortcuts and show that their severity varies across models and datasets. We further investigate potential contributing factors from both data and model perspectives to understand when and why such shortcuts arise. To mitigate these behaviors, we propose Factual–Counterfactual Differential Learning (FCDL), which strengthens models' reliance on target-defining information by contrasting localization responses at the ground-truth target location between matched and mismatched query–prompt pairs. Experimental results demonstrate that FCDL substantially reduces shortcut retention while generally maintaining or improving localization accuracy under complete-input conditions. Nevertheless, residual shortcuts indicate that this issue remains unresolved. Overall, our findings reveal a discrepancy between localization correctness and task-consistent input dependencies, highlighting the need for CVOGL evaluation to assess not only whether models localize targets correctly, but also whether their predictions are grounded in the target-defining information required by the task.
\end{abstract}
 

\section{Introduction}
\IEEEPARstart{C}{ross-view} object geo-localization (CVOGL) aims to locate a query-specified object in a satellite reference image using a ground- or drone-view observation and a point prompt. Recent methods have substantially improved localization performance through advances in cross-view representation learning, attention mechanisms, point-prompt understanding, geometric modeling, and fine-grained prediction~\cite{li2025vageo,zhang2025halo,zhang2025recot,zhang2025geoformer,Ling2025Afgeo,zhang2025breaking,lv2026MOgeo,chen2026hisymgeo,fan2026multi,wang2026gageo,GAV2026grounding}.

\begin{figure}[t]
    \centering
    \includegraphics[width=\linewidth]{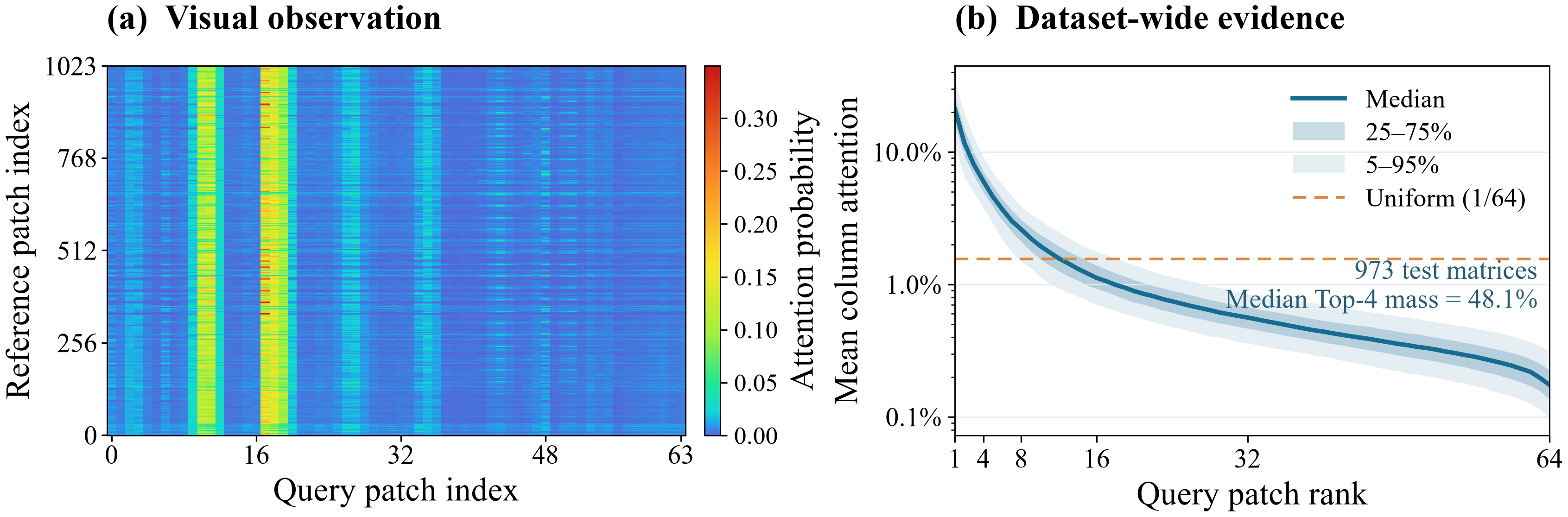}
    \caption{Column-wise concentration of cross-view attention in TROGeo~\cite{zhang2025breaking} on the CVOGL~\cite{sun2023cross} drone test set. (a) A representative attention matrix exhibiting vertical stripes, with query-image patches along the horizontal axis and reference-image patches along the vertical axis. (b) Dataset-wide distribution of ranked mean column attention across 973 test matrices. Columns are ranked independently within each matrix. The solid curve denotes the median, and the shaded bands indicate the 25th--75th and 5th--95th percentiles. The vertical axis uses a logarithmic scale, and the dashed line denotes uniform attention ($1/64$).}
    \label{fig:attention_concentration}
\end{figure}

However, a closer look at cross-view attention reveals a consistent pattern. As illustrated in Fig.~\ref{fig:attention_concentration}(a), the attention matrix exhibits pronounced vertical stripes: a small subset of query patches receives disproportionately high attention from a large number of reference patches, while most query patches receive relatively little attention. This behavior is not limited to individual examples. As shown in Fig.~\ref{fig:attention_concentration}(b), the four most attended query columns account for a median of 48.1\% of the attention mass across 973 test matrices, far exceeding the 6.25\% expected under uniform attention. Such stripe-like attention patterns are counterintuitive for cross-view localization. Since query and reference images depict the same geographic scene from different viewpoints, cross-view attention is expected to facilitate spatially varying correspondences between their patches. However, the observed vertical stripes indicate that numerous reference patches consistently attend to only a few query patches, rather than exhibiting spatially differentiated interactions. This unexpected behavior raises a fundamental question: \textbf{does accurate localization genuinely depend on the query image and point prompt as required by the task, or can models achieve correct predictions through alternative cues that bypass these inputs?}

\begin{figure}[t]
    \centering
    \includegraphics[width=\linewidth]{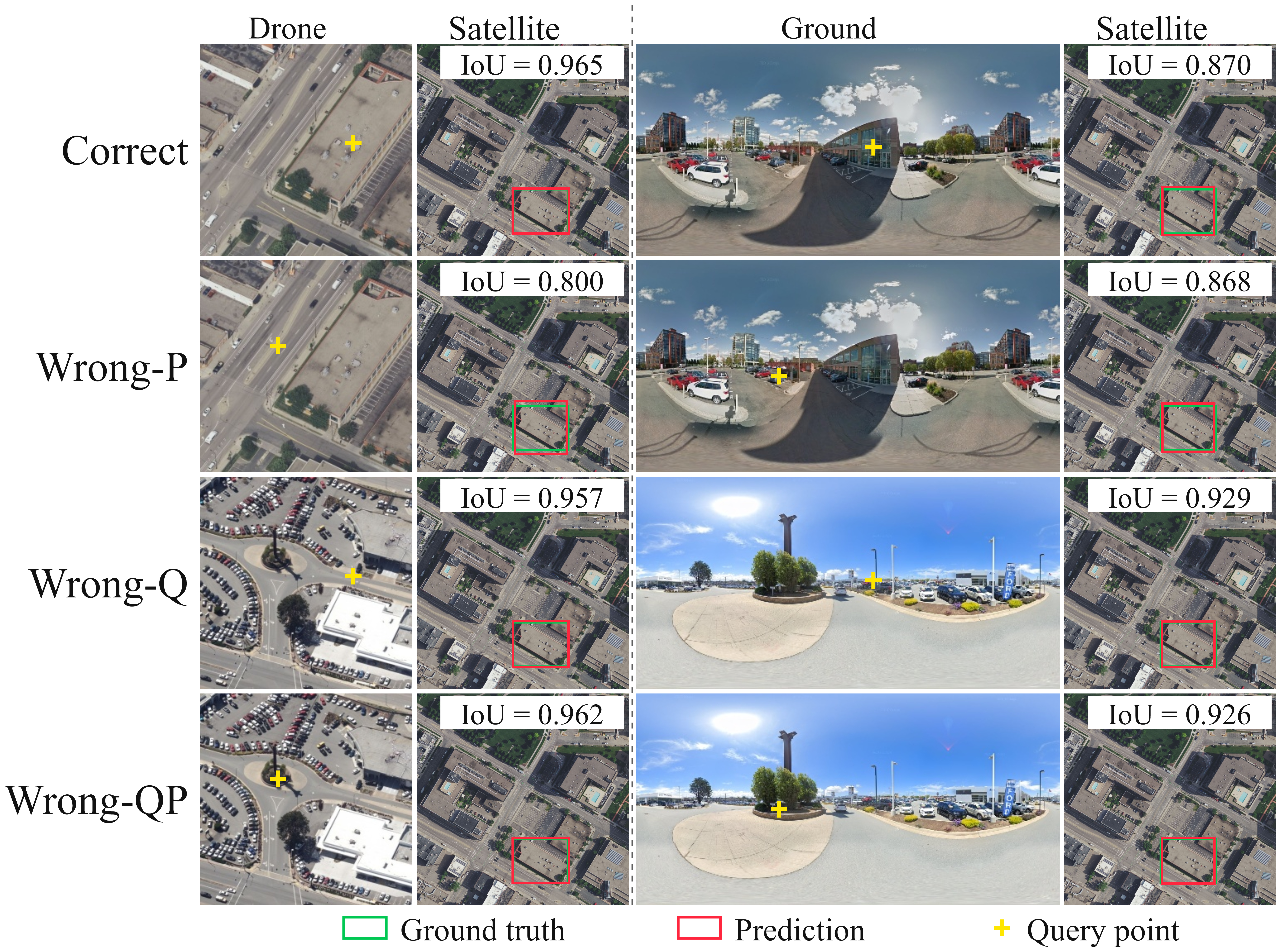}
    \caption{Qualitative results of DetGeo~\cite{sun2023cross} on CVOGL. Left: drone-to-satellite; right: ground-to-satellite. Rows show Correct (dataset-provided inputs), Wrong-P (incorrect query point), Wrong-Q (query image mismatched with the satellite reference), and Wrong-QP (both inputs mismatched). The satellite reference and ground truth remain fixed. Yellow crosses mark query points; green and red boxes indicate ground truth and predictions, respectively. DetGeo localizes the original target despite input mismatches.}
    \label{fig:detgeo_cvogl_wrong_interventions}
\end{figure}

To investigate this question, we first conduct exploratory experiments on the CVOGL~\cite{sun2023cross} dataset by replacing the query image, the point prompt, or both with mismatched inputs from other samples. As illustrated in Fig.~\ref{fig:detgeo_cvogl_wrong_interventions}, some originally correct predictions remain correct even when these inputs are mismatched. This counterintuitive phenomenon suggests a discrepancy between localization correctness and the input dependencies required by the task, which we refer to as \textit{task-level reasoning shortcuts}.

To systematically diagnose and quantify these behaviors, we establish an input intervention framework that examines model responses when target-defining information is removed or replaced with mismatched information from other samples. Within this framework, we introduce the standardized one diagnostic protocol, which replaces the query image, the point prompt, or both with all-ones inputs while keeping the satellite reference image and original target annotation unchanged. Based on the types of target-defining information disrupted by the interventions, we categorize task-level reasoning shortcuts into different types and introduce the Shortcut Retention Rate (SR) to quantify their severity. Specifically, SR measures the proportion of originally correct predictions that remain correct after intervention. Evaluations of representative methods on four benchmark datasets, namely CVOGL~\cite{sun2023cross}, CMA-Loc~\cite{wang2026gageo}, VIGOR-Building~\cite{MTMGeo}, and CMLocation~\cite{lv2026MOgeo}, confirm the existence of task-level reasoning shortcuts on all four datasets. The standardized one protocol and SR further enable quantitative comparisons of shortcut severity across the evaluated models and datasets.

We further investigate the potential causes of task-level reasoning shortcuts from both data and model perspectives. Specifically, we examine the roles of localization supervision, spatial biases in training annotations, target multiplicity, and model characteristics. Our results suggest that spatial biases may provide alternative localization cues and that shortcut retention generally decreases as the number of annotated targets per query image increases. Differences in shortcut severity across models further suggest that model-related factors may also contribute to these behaviors.

To mitigate task-level reasoning shortcuts, we propose Factual--Counterfactual Differential Learning (FCDL). By pairing the same satellite reference image with matched and mismatched combinations of query images and point prompts, FCDL encourages stronger localization responses to factual inputs than counterfactual inputs at the ground-truth target location. Experiments on three benchmark datasets demonstrate that FCDL substantially reduces shortcut retention while generally maintaining or improving localization accuracy. However,  the persistence of residual shortcuts indicates that the proposed mitigation strategy does not fully resolve the issue.


The main contributions are as follows:
\begin{itemize}

\item \textbf{Discovery of Task-Level Reasoning Shortcuts.} We discover that CVOGL models can correctly localize the original target even when the query image, point prompt, or both are deprived of their original information. We identify this discrepancy between localization correctness and task-consistent input dependencies as task-level reasoning shortcuts and verify their existence on four benchmark datasets.

\item \textbf{Systematic Diagnosis and Analysis of Task-Level Reasoning Shortcuts.} We introduce the standardized one diagnostic protocol to diagnose and categorize shortcut behaviors, and propose the Shortcut Retention Rate (SR) to quantify their severity. We further investigate the potential causes of these shortcuts by analyzing localization supervision, spatial target distributions, target multiplicity, and model characteristics.

\item \textbf{Shortcut Mitigation via Factual--Counterfactual Differential Learning.} We propose FCDL, a counterfactual training strategy that strengthens models' reliance on task-required information by contrasting localization responses at the ground-truth target location between factual and counterfactual inputs. Experiments demonstrate that FCDL substantially reduces shortcut retention while achieving competitive or improved localization accuracy.

\end{itemize}

\section{related work}
\subsection{Cross-View Object Geo-Localization.}
Cross-view geo-localization (CVGL) aims to establish spatial correspondences between images captured from different viewpoints. A major line of research has focused on image-level retrieval between ground- or aerial-view images and satellite imagery~\cite{zhang2024geodtr+,zhang2024aligning,chen2025multilevel,song2026geobridge,wen2026weatherprompt,ye2026exploring,zong2026rethinking}. However, conventional image-level retrieval primarily localizes the query camera or its surrounding scene rather than individual objects within the query image. To address this limitation, Cross-View Object Geo-Localization (CVOGL) extends scene-level geo-localization to fine-grained object-level localization, aiming to locate a specified query object within a satellite reference image~\cite{sun2023cross}.

Subsequent studies have advanced CVOGL through improved cross-view representation learning~\cite{zhang2025recot,zhang2026mopuav,lv2026MOgeo,chen2026hisymgeo,fan2026multi,zhang2025halo,li2025vageo,Ling2025Afgeo,GAV2026grounding}, multi-task learning~\cite{GeoMatch,wang2026gageo}, and more fine-grained localization designs, including coarse-to-fine refinement~\cite{zhang2025recot}, oriented bounding-box prediction~\cite{fu2026osgeo}, semantic-mask localization~\cite{zhang2025breaking}, and multi-object localization~\cite{lv2026MOgeo}. These developments have substantially improved localization accuracy and expanded CVOGL from single- to multi-object settings and from ground- to drone-view queries. Nevertheless, existing studies primarily focus on improving localization performance and addressing increasingly complex application scenarios, while whether correct predictions genuinely depend on the target-defining information required by the task remains largely unexplored.

\subsection{Shortcut Learning and Multimodal Grounding}
Shortcut learning describes the tendency of models to exploit predictive cues that bypass intended task requirements~\cite{geirhos2020shortcut}. Previous studies have shown that models may rely on unintended cues, such as textures, backgrounds, and dataset artifacts~\cite{geirhos2019imagenet,lapuschkin2019unmasking}. The formation of such shortcuts has been associated with feature accessibility, data distributions, and optimization biases~\cite{hermann2024foundations,puli2023dont}. These observations have motivated various approaches to shortcut identification and mitigation, including robust optimization, bias-guided learning, and sample reweighting~\cite{sagawa2020distributionally,nam2020learning,liu2021just,zheng2025shortcutprobe,zhou2025hull}.

Similar concerns have been raised in natural language processing and multimodal learning, where models may exploit linguistic heuristics, language priors, and multimodal co-occurrences~\cite{mccoy2019right,agrawal2018dont,cadene2019rubi,dancette2021beyond,si2022language}. Related studies have revealed limitations in compositional matching, relation binding, and negation understanding~\cite{thrush2022winoground,yuksekgonul2023bags,alhamoud2025negation}. In visual grounding, strong localization performance can coexist with limited reliance on referring expressions or their linguistic structures~\cite{cirik2018visual,akula2020words}. Subsequent studies have investigated compositional reasoning, language--location biases, and adversarial robustness~\cite{liu2019clevrref,chen2020copsref,huang2022deconfounded,zhang2023critical}. Recent efforts have further improved grounding evaluation through richer referring expressions, hard distractors, and ungroundable queries~\cite{chen2025refl4,dong2026refadv,li2026groundingme}, as well as investigations of modality biases, referential consistency, and supporting visual evidence~\cite{li2026bare,li2026instancebench,guo2026consistency}. Collectively, these studies highlight that prediction correctness does not necessarily imply appropriate reliance on task-relevant information~\cite{ross2017right}.

Unlike conventional visual grounding tasks, CVOGL requires models to identify a target specified jointly by a query image and a point prompt and localize it in a satellite reference image. However, existing CVOGL studies primarily focus on localization accuracy, leaving the dependence of correct predictions on these inputs insufficiently investigated. Our work addresses this issue by systematically intervening on the query image and point prompt to diagnose and quantify task-level reasoning shortcuts in CVOGL.

\section{Diagnosing Task-Level Reasoning Shortcuts}

\subsection{Problem Formulation.}
Cross-view object geo-localization (CVOGL) aims to locate a query-specified target in a satellite reference image. Given a satellite reference image $R$, a query image $Q$, and a point prompt $P$, a CVOGL model $f_\theta$ predicts the target location in the reference coordinate system as
\begin{equation}
    \hat{Y}=f_\theta(R,Q,P),
    \label{eq:cvogl_formulation}
\end{equation}
where $\hat{Y}$ and $Y$ denote the predicted and ground-truth target locations, respectively. Successful CVOGL requires not only spatially accurate localization but also correct identification of the query-specified target. Therefore, the predicted location should depend on the target-defining information jointly provided by $Q$ and $P$.

\subsection{Standardized one Diagnostic Protocol.}
To examine whether correct localization depends on the query image and point prompt, we consider input interventions that remove or replace their original information. However, zero replacement may conceal shortcut behaviors by directly suppressing features through multiplicative masking, while mismatched replacement may introduce variability depending on the selected samples. We therefore introduce a standardized diagnostic protocol, termed one, which replaces the query image $Q$, the point prompt $P$, or both with all-ones tensors while keeping the satellite reference image $R$ and original target annotation $Y$ fixed. This protocol provides consistent and reproducible diagnostic conditions across models and datasets.

Specifically, the selected inputs are replaced with all-ones tensors of the same dimensions, denoted as $Q_{\mathbf{1}}$ and $P_{\mathbf{1}}$, respectively. We construct four input configurations:
\begin{equation}
\begin{aligned}
\hat{Y}_{RQP} &= f_\theta(R,Q,P), \qquad
\hat{Y}_{RQ} = f_\theta(R,Q,P_{\mathbf{1}}),\\
\hat{Y}_{RP} &= f_\theta(R,Q_{\mathbf{1}},P), \qquad
\hat{Y}_{R} = f_\theta(R,Q_{\mathbf{1}},P_{\mathbf{1}}).
\end{aligned}
\label{eq:one_predictions}
\end{equation}
Here, $\hat{Y}_{RQP}$ represents the prediction under complete inputs, while $\hat{Y}_{RQ}$, $\hat{Y}_{RP}$, and $\hat{Y}_{R}$ correspond to predictions obtained by replacing the point prompt, query image, and both inputs, respectively. By comparing these predictions against the original target annotation, one provides standardized intervention conditions for examining model sensitivity to target-defining information.

\subsection{Shortcut Categorization and Evaluation Metrics.}
Based on the types of target-defining information disrupted by the interventions, we distinguish three categories of task-level reasoning shortcuts: query-image shortcuts, point-prompt shortcuts, and joint-input shortcuts. These categories correspond to originally correct predictions that remain correct after replacing $Q$, $P$, or both, respectively, and are not necessarily mutually exclusive.

\noindent\textbf{Localization Accuracy.} Following~\cite{sun2023cross}, we evaluate localization accuracy using the intersection over union (IoU) between the predicted bounding box $\hat{Y}_i$ and the ground-truth bounding box $Y_i$ for sample $i$:
\begin{equation}
\mathrm{IoU}(\hat{Y}_i,Y_i)=\frac{|\hat{Y}_i\cap Y_i|}{|\hat{Y}_i\cup Y_i|},
\label{eq:iou}
\end{equation}
where $|\hat{Y}_i\cap Y_i|$ and $|\hat{Y}_i\cup Y_i|$ denote the intersection and union areas, respectively. Given an IoU threshold $t$, localization accuracy is defined as
\begin{equation}
\mathrm{Acc}@t=\frac{1}{N}\sum_{i=1}^{N}a_i(t),
\label{eq:localization_accuracy}
\end{equation}
where $N$ denotes the number of evaluation samples and $a_i(t)$ is the binary correctness indicator:
\begin{equation}
a_i(t)=\begin{cases}1,&\mathrm{IoU}(\hat{Y}_i,Y_i)\geq t,\\0,&\text{otherwise}.\end{cases}
\label{eq:localization_correctness}
\end{equation}
We primarily report Acc@50, corresponding to an IoU threshold of $0.5$.

\noindent\textbf{Shortcut Retention Rate.} To quantify the severity of task-level reasoning shortcuts, we introduce the Shortcut Retention Rate (SR), which measures the proportion of originally correct predictions that remain correct after input intervention:
\begin{equation}
\mathrm{SR}_{c}(t)=\frac{\sum_{i=1}^{N}a_i(t)a_i^{c}(t)}{\sum_{i=1}^{N}a_i(t)},
\label{eq:shortcut_retention}
\end{equation}
where $a_i(t)$ and $a_i^{c}(t)$ denote the correctness indicators under complete inputs and intervention $c$, respectively, and $c\in\{Q,P,QP\}$ denotes the replacement of the query image, point prompt, or both with all-ones inputs. Throughout this work, we use $t=0.5$ for SR evaluation and denote the corresponding metrics as $\mathrm{SR}_{Q}$, $\mathrm{SR}_{P}$, and $\mathrm{SR}_{QP}$. SR is defined when $\sum_{i=1}^{N}a_i(t)>0$. A higher SR indicates more pronounced shortcut behaviors.

\subsection{Datasets.}
We conduct experiments on four cross-view object geo-localization benchmarks: CVOGL~\cite{sun2023cross}, CMLocation~\cite{lv2026MOgeo}, CMA-Loc~\cite{wang2026gageo}, and VIGOR-Building~\cite{MTMGeo}.
CVOGL contains 5,836 satellite images, 5,279 drone-view images, and 5,279 ground-view images, supporting both Ground-to-Satellite and Drone-to-Satellite localization. Each query target is specified by a point prompt, with its corresponding location annotated by a bounding box in the satellite reference image.
CMLocation provides two versions, V1 and V2, each containing 12,760 cross-view image pairs and 31,944 object instances. V1 adopts center-aligned and north-oriented image pairs, while V2 introduces additional viewpoint variations through random cropping, flipping, and scaling.
CMA-Loc contains 223,767 cross-view instance pairs from 77.2K geographic locations, covering both Ground-to-Satellite and Drone-to-Satellite scenarios. It supports multiple target prompts, including points, bounding boxes, and segmentation masks.
VIGOR-Building contains 18,864 building instances from 3,438 ground-satellite image pairs across three U.S. cities, providing an additional benchmark for cross-view localization evaluation.

\subsection{Baseline Methods.}
To systematically investigate task-level reasoning shortcuts across different CVOGL methods, we evaluate nine representative approaches: DetGeo~\cite{sun2023cross}, VAGeo~\cite{li2025vageo}, AFGeo~\cite{Ling2025Afgeo}, HALO~\cite{zhang2025halo}, TROGeo~\cite{zhang2025breaking}, MOGeo~\cite{lv2026MOgeo}, GAGeo~\cite{wang2026gageo}, HiSymGeo~\cite{chen2026hisymgeo}, and MoPT~\cite{zhang2026mopuav}. All methods are trained using the original query image $Q$, point prompt $P$, and satellite reference image $R$, following their respective original training strategies without any input interventions. During evaluation, we report conventional localization accuracy under complete inputs and additionally measure $\mathrm{SR}_{Q}$, $\mathrm{SR}_{P}$, and $\mathrm{SR}_{QP}$ under the standardized one diagnostic protocol. All experiments are conducted using Python 3.9 and PyTorch 2.4.

\subsection{Shortcut Behaviors Across Datasets and Methods.}

\noindent\textbf{Results on CVOGL.}
Table~\ref{tab:cvogl_intervention_acc50_sr} presents the results of representative methods on the CVOGL validation and test sets. We observe substantial shortcut retention across multiple models, even when both target-defining inputs are replaced. On the Ground-to-Satellite test set, DetGeo and TROGeo achieve $\mathrm{SR}_{QP}$ values of 84.21\% and 92.14\%, respectively, indicating that a large proportion of their originally correct predictions remain correct without the original query image or point prompt. Particularly, MoPT exhibits nearly 100\% retention under all three interventions across both viewing scenarios. However, shortcut severity varies considerably across methods. For instance, MOGeo and TROGeo exhibit substantially different $\mathrm{SR}_{QP}$ values of 9.17\% and 92.14\%, respectively, despite their similar localization accuracy. These results demonstrate that similar localization accuracy does not necessarily correspond to similar shortcut retention. Moreover, many methods exhibit particularly high $\mathrm{SR}_{P}$ values, suggesting that their originally correct predictions are often preserved despite replacing the original point prompt. The observed differences are broadly consistent across validation and test sets, indicating that they are not restricted to isolated evaluation examples.

\begin{table*}[t]
\caption{Localization accuracy (Acc@50, \%) and shortcut retention (SR, \%) of baseline methods under the standardized one protocol on the CVOGL validation and test sets. Blue columns report localization accuracy with original inputs ($\uparrow$), while orange columns report shortcut retention after replacing the subscripted inputs with all-ones tensors ($\downarrow$). SR is computed over samples correctly localized with original inputs. The same metrics and color conventions apply to subsequent tables and are not repeated.}
\label{tab:cvogl_intervention_acc50_sr}
\centering
\scriptsize
\setlength{\tabcolsep}{2.2pt}
\renewcommand{\arraystretch}{1.15}
\resizebox{\textwidth}{!}{%
\begin{tabular}{l*{4}{GHHH}}
\toprule
\multirow{3}{*}{Method} & \multicolumn{8}{c}{Ground $\rightarrow$ Satellite} & \multicolumn{8}{c}{Drone $\rightarrow$ Satellite}\\
\cmidrule(lr){2-9}\cmidrule(lr){10-17}
& \multicolumn{4}{c}{Validation} & \multicolumn{4}{c}{Test} & \multicolumn{4}{c}{Validation} & \multicolumn{4}{c}{Test}\\
\cmidrule(lr){2-5}\cmidrule(lr){6-9}\cmidrule(lr){10-13}\cmidrule(lr){14-17}
& \AccHead & \SRHead{QP} & \SRHead{P} & \SRHead{Q}
& \AccHead & \SRHead{QP} & \SRHead{P} & \SRHead{Q}
& \AccHead & \SRHead{QP} & \SRHead{P} & \SRHead{Q}
& \AccHead & \SRHead{QP} & \SRHead{P} & \SRHead{Q}\\
\midrule
DetGeo~\cite{sun2023cross} & 43.01 & 76.32 & 92.95 & 76.57 & 42.96 & 84.21 & 94.50 & 84.69 & 54.39 & 50.20 & 77.49 & 46.61 & 52.93 & 49.13 & 83.11 & 43.50\\
VAGeo~\cite{li2025vageo} & 46.26 & 63.93 & 89.23 & 65.57 & 44.50 & 61.43 & 91.92 & 64.43 & 52.98 & 52.56 & 77.30 & 46.63 & 54.27 & 48.11 & 80.30 & 42.23\\
AFGeo~\cite{Ling2025Afgeo} & 48.54 & 73.66 & 98.66 & 74.11 & 47.07 & 66.16 & 98.25 & 69.21 & 61.21 & 28.32 & 90.62 & 33.98 & 64.23 & 29.28 & 92.00 & 31.04\\
HALO~\cite{zhang2025halo} & 46.91 & 79.68 & 81.06 & 69.28 & 49.85 & 78.35 & 83.51 & 70.31 & 64.46 & 48.40 & 44.87 & 51.76 & 63.31 & 47.73 & 48.21 & 51.79\\
TROGeo~\cite{zhang2025breaking} & 46.05 & 86.82 & 98.35 & 86.59 & 47.07 & 92.14 & 98.91 & 92.14 & 66.20 & 53.03 & 81.01 & 52.54 & 67.42 & 45.27 & 82.32 & 47.10\\
MOGeo~\cite{lv2026MOgeo} & 44.42 & 10.24 & 58.54 & 11.22 & 47.07 & 9.17 & 55.24 & 13.97 & 58.72 & 41.33 & 59.04 & 40.04 & 59.71 & 39.24 & 65.23 & 36.66\\
GAGeo~\cite{wang2026gageo} & 67.50 & 40.13 & 77.37 & 41.57 & 72.35 & 43.32 & 79.26 & 45.88 & 84.72 & 33.12 & 62.02 & 35.04 & 88.18 & 37.30 & 61.66 & 39.39\\
HiSymGeo~\cite{chen2026hisymgeo} & 43.01 & 82.12 & 86.65 & 80.35 & 41.83 & 84.52 & 87.22 & 83.78 & 58.94 & 46.51 & 44.67 & 50.18 & 59.71 & 42.00 & 46.82 & 46.13\\
MoPT~\cite{zhang2026mopuav} & 30.77 & 99.65 & 100.00 & 99.65 & 32.68 & 100.00 & 99.69 & 100.00 & 34.24 & 100.00 & 99.68 & 100.00 & 33.09 & 100.00 & 100.00 & 100.00\\
\bottomrule
\end{tabular}%
}
\end{table*}

\begin{table}[t]
\caption{Localization accuracy (Acc@50, \%) and shortcut retention (SR, \%) of baseline methods on the VIGOR-Building validation and test sets under the one protocol. Subscripts denote inputs replaced by all-ones tensors. Arrows indicate preferred metric directions.}
\label{tab:vigor_building_intervention_acc50_sr}
\centering
\scriptsize
\setlength{\tabcolsep}{1pt}
\renewcommand{\arraystretch}{1.15}
\begin{tabular}{@{}l*{2}{GHHH}@{}}
\toprule
\multirow{2}{*}{Method} & \multicolumn{4}{c}{Validation} & \multicolumn{4}{c}{Test}\\
\cmidrule(lr){2-5}\cmidrule(lr){6-9}
& \AccHead & \SRHead{QP} & \SRHead{P} & \SRHead{Q}
& \AccHead & \SRHead{QP} & \SRHead{P} & \SRHead{Q}\\
\midrule
DetGeo& 47.71 & 38.14 & 35.95 & 37.85 & 48.01 & 42.44 & 38.66 & 42.88\\
TROGeo & 71.74 & 36.21 & 28.75 & 41.24 & 70.20 & 37.57 & 31.81 & 44.83\\
MOGeo & 37.85 & 18.35 & 24.95 & 20.00 & 37.12 & 23.31 & 26.13 & 24.62\\
GAGeo & 97.43 & 19.89 & 23.31 & 73.27 & 95.25 & 22.42 & 23.74 & 71.58\\
\bottomrule
\end{tabular}
\end{table}

\begin{table*}[t]
\caption{Localization accuracy (Acc@50, \%) and shortcut retention (SR, \%) of baseline methods on the CMLocation V1 and V2 validation and test sets under the standardized one protocol.}
\label{tab:cmlocation_intervention_acc50_sr}
\centering
\scriptsize
\setlength{\tabcolsep}{1.5pt}
\renewcommand{\arraystretch}{1.15}
\resizebox{\textwidth}{!}{%
\begin{tabular}{l*{4}{GHHH}}
\toprule
\multirow{3}{*}{Method} & \multicolumn{8}{c}{CMLocation V1} & \multicolumn{8}{c}{CMLocation V2}\\
\cmidrule(lr){2-9}\cmidrule(lr){10-17}
& \multicolumn{4}{c}{Validation} & \multicolumn{4}{c}{Test} & \multicolumn{4}{c}{Validation} & \multicolumn{4}{c}{Test}\\
\cmidrule(lr){2-5}\cmidrule(lr){6-9}\cmidrule(lr){10-13}\cmidrule(lr){14-17}
& \AccHead & \SRHead{QP} & \SRHead{P} & \SRHead{Q}
& \AccHead & \SRHead{QP} & \SRHead{P} & \SRHead{Q}
& \AccHead & \SRHead{QP} & \SRHead{P} & \SRHead{Q}
& \AccHead & \SRHead{QP} & \SRHead{P} & \SRHead{Q}\\
\midrule
DetGeo~\cite{sun2023cross} & 55.33 & 30.81 & 32.20 & 78.07 & 55.00 & 31.17 & 32.42 & 75.56 & 32.56 & 98.76 & 99.00 & 98.70 & 31.79 & 98.37 & 99.02 & 98.37\\
VAGeo~\cite{li2025vageo} & 56.50 & 26.68 & 26.21 & 71.36 & 57.06 & 26.24 & 26.37 & 70.01 & 33.98 & 97.14 & 99.82 & 97.57 & 33.06 & 98.22 & 100.00 & 98.67\\
MOGeo~\cite{lv2026MOgeo} & 62.58 & 16.93 & 31.69 & 39.05 & 62.92 & 16.73 & 32.12 & 39.07 & 37.40 & 44.05 & 61.50 & 41.43 & 36.63 & 44.59 & 60.54 & 41.11\\
TROGeo~\cite{zhang2025breaking} & 31.73 & 97.04 & 99.76 & 96.98 & 31.27 & 97.96 & 99.83 & 97.96 & 33.04 & 96.92 & 99.71 & 96.98 & 32.17 & 96.36 & 99.63 & 96.36\\
\bottomrule
\end{tabular}%
}
\vspace{1mm}
\end{table*}

\begin{table*}[t]
\caption{Localization accuracy (Acc@50, \%) and shortcut retention (SR, \%) of CMA-Loc-trained baseline models on the CMA-Loc seen and unseen sets under the standardized one protocol.}
\label{tab:cmaloc_original_ones_acc50_sr}
\centering
\scriptsize
\setlength{\tabcolsep}{1.5pt}
\renewcommand{\arraystretch}{1.15}
\resizebox{\textwidth}{!}{%
\begin{tabular}{l*{4}{GHHH}}
\toprule
\multirow{3}{*}{Method} & \multicolumn{8}{c}{Ground $\rightarrow$ Satellite} & \multicolumn{8}{c}{Drone $\rightarrow$ Satellite}\\
\cmidrule(lr){2-9}\cmidrule(lr){10-17}
& \multicolumn{4}{c}{Seen} & \multicolumn{4}{c}{Unseen} & \multicolumn{4}{c}{Seen} & \multicolumn{4}{c}{Unseen}\\
\cmidrule(lr){2-5}\cmidrule(lr){6-9}\cmidrule(lr){10-13}\cmidrule(lr){14-17}
& \AccHead & \SRHead{QP} & \SRHead{P} & \SRHead{Q}
& \AccHead & \SRHead{QP} & \SRHead{P} & \SRHead{Q}
& \AccHead & \SRHead{QP} & \SRHead{P} & \SRHead{Q}
& \AccHead & \SRHead{QP} & \SRHead{P} & \SRHead{Q}\\
\midrule
DetGeo~\cite{sun2023cross} & 34.63 & 63.40 & 60.28 & 90.21 & 33.90 & 61.30 & 51.83 & 93.37 & 32.51 & 11.41 & 5.07 & 11.13 & 33.27 & 17.44 & 1.34 & 12.97\\
GAGeo~\cite{wang2026gageo} & 79.08 & 36.58 & 63.79 & 34.97 & 70.69 & 24.14 & 66.77 & 24.27 & 91.58 & 2.10 & 1.55 & 2.85 & 92.61 & 3.37 & 1.98 & 3.69\\
\bottomrule
\end{tabular}%
}
\end{table*}

\noindent\textbf{Results on VIGOR-Building.}
As shown in Table~\ref{tab:vigor_building_intervention_acc50_sr}, shortcut retention is also observed on VIGOR-Building, but its magnitude and intervention-specific patterns differ from those on CVOGL. On the test set, the $\mathrm{SR}_{QP}$ values of DetGeo, TROGeo, MOGeo, and GAGeo are 42.44\%, 37.57\%, 23.31\%, and 22.42\%, respectively. These results reveal considerable differences across methods under the same benchmark setting. Notably, GAGeo achieves an Acc@50 of 95.25\%, yet its $\mathrm{SR}_{Q}$ remains as high as 71.58\%, indicating that high localization accuracy can coexist with substantial retention when the query image is replaced. Furthermore, unlike the patterns observed for many methods on CVOGL, GAGeo exhibits a much higher $\mathrm{SR}_{Q}$ than $\mathrm{SR}_{P}$ on VIGOR-Building (71.58\% versus 23.74\%). This suggests that the relative sensitivity to query-image and point-prompt interventions is not consistent across methods and datasets.

\noindent\textbf{Results on CMLocation.}
Table~\ref{tab:cmlocation_intervention_acc50_sr} reveals particularly pronounced differences between CMLocation V1 and V2. On the test sets, DetGeo's $\mathrm{SR}_{QP}$ increases from 31.17\% on V1 to 98.37\% on V2, while VAGeo exhibits a similarly large difference, from 26.24\% to 98.22\%. In contrast, MOGeo shows comparatively lower retention on both versions, with $\mathrm{SR}_{QP}$ values of 16.73\% and 44.59\%, respectively. TROGeo maintains extremely high retention on both datasets, reaching 97.96\% on V1 and 96.36\% on V2. These results highlight two complementary observations. First, the same method can exhibit markedly different shortcut severity across dataset versions. Second, methods evaluated on the same dataset version can still exhibit substantially different retention rates. The differences also depend on the intervention type. For example, DetGeo achieves an $\mathrm{SR}_{Q}$ of 75.56\% but an $\mathrm{SR}_{P}$ of only 32.42\% on the V1 test set, whereas both values approach 100\% on V2. Together, these findings suggest that shortcut behavior is associated with both dataset and method settings rather than following a uniform pattern.

\noindent\textbf{Results on CMA-Loc.}
Table~\ref{tab:cmaloc_original_ones_acc50_sr} further examines CMA-Loc-trained models across Ground-to-Satellite and Drone-to-Satellite settings, including seen and unseen splits. A pronounced difference emerges between the two viewing scenarios. For DetGeo, $\mathrm{SR}_{QP}$ reaches 63.40\% and 61.30\% on the ground-view seen and unseen sets, respectively, but decreases to 11.41\% and 17.44\% in the corresponding drone-view settings. GAGeo exhibits a similar contrast, with ground-view $\mathrm{SR}_{QP}$ values of 36.58\% and 24.14\%, compared with only 2.10\% and 3.37\% for drone-view localization. Intervention-specific differences are also apparent. For example, GAGeo retains 63.79\% and 66.77\% of its originally correct ground-view predictions when the point prompt is replaced, despite substantially lower retention when both inputs are replaced. These observations demonstrate that shortcut severity can differ considerably across query viewpoints and intervention conditions, even within the same benchmark and model family. The contrasting behaviors are observed on both seen and unseen splits.

\noindent\textbf{Overall Findings.}
Taken together, the four benchmarks provide consistent evidence that task-level reasoning shortcuts are not confined to a single dataset or method. More importantly, their severity is highly heterogeneous. The same method can exhibit substantially different shortcut retention across datasets and viewing scenarios, while different methods can show markedly different retention rates under the same evaluation setting. The relative severity of different shortcut categories also varies considerably across models and datasets. In addition, the discrepancy between Acc@50 and SR demonstrates that conventional localization accuracy alone cannot adequately characterize models' dependence on target-defining information. These findings suggest that shortcut severity is associated with both data-related and method-related factors, motivating further investigation into the conditions under which such behaviors emerge.

\begin{figure*}[t]
    \centering
    \includegraphics[width=\linewidth]{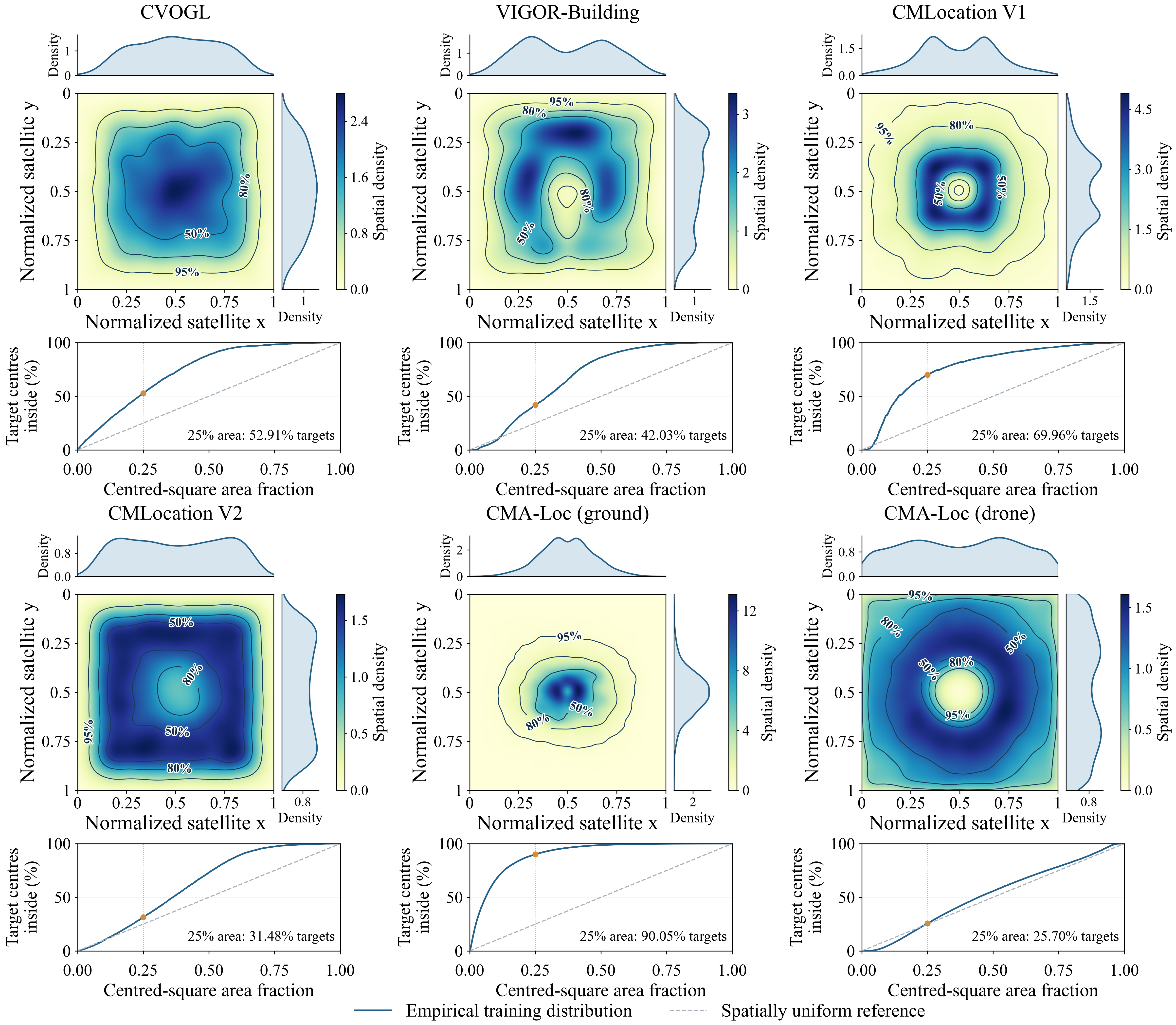}
    \caption{Training-set spatial distributions of annotated target centres across four datasets: CVOGL, VIGOR-Building, CMLocation, and CMA-Loc. The six panels show CVOGL, VIGOR-Building, CMLocation V1, CMLocation V2, CMA-Loc with ground-view queries, and CMA-Loc with drone-view queries, respectively, in reading order. Within each panel, the upper plot shows the target-centre density in normalized satellite-image coordinates, together with horizontal and vertical marginal densities. Contours enclose 50\%, 80\%, and 95\% of the estimated probability mass; density colour scales are set independently. The lower plot shows the percentage of target centres within a centred square as its area increases. The dashed line represents a spatially uniform distribution, and the orange marker indicates the proportion within the central 25\% of image area.}
    \label{fig:training_target_spatial_distribution}
\end{figure*}

\begin{table*}[t]
\centering
\caption{Regional localization accuracy and shortcut retention of GAGeo (Joint) on CVOGL. Acc@50 is measured under Correct, and $\mathrm{SR}_{QP}$ is measured under One-QP. All values are percentages.}
\label{tab:gageo_joint_cvogl_spatial}
\small
\setlength{\tabcolsep}{4pt}
\begin{tabular}{lcccccccc}
\toprule
& \multicolumn{4}{c}{Ground $\rightarrow$ Satellite}
& \multicolumn{4}{c}{Drone $\rightarrow$ Satellite} \\
\cmidrule(lr){2-5}\cmidrule(lr){6-9}
& \multicolumn{2}{c}{Validation} & \multicolumn{2}{c}{Test}
& \multicolumn{2}{c}{Validation} & \multicolumn{2}{c}{Test} \\
\cmidrule(lr){2-3}\cmidrule(lr){4-5}
\cmidrule(lr){6-7}\cmidrule(lr){8-9}
Spatial region
& Acc@50$\uparrow$ & $\mathrm{SR}_{QP}\downarrow$
& Acc@50$\uparrow$ & $\mathrm{SR}_{QP}\downarrow$
& Acc@50$\uparrow$ & $\mathrm{SR}_{QP}\downarrow$
& Acc@50$\uparrow$ & $\mathrm{SR}_{QP}\downarrow$ \\
\midrule
I \enspace Centre ($0$--$25\%$)
& 73.51 & 49.72 & 76.34 & 52.02 & 87.27 & 42.59 & 89.71 & 46.56 \\
II \enspace Centre ($25$--$50\%$)
& 65.94 & 31.46 & 74.72 & 37.92 & 86.38 & 25.45 & 92.50 & 32.13 \\
III \enspace Outside ($>50\%$)
& 46.02 & 9.62 & 50.39 & 15.62 & 69.03 & 8.97 & 70.08 & 11.24 \\
\bottomrule
\end{tabular}
\end{table*}

\section{Analysis of Potential Causes of Task-Level Reasoning Shortcuts}
\label{sec:shortcut-analysis}
In this section, we investigate the potential causes of task-level reasoning shortcuts from two perspectives: task supervision and dataset characteristics. We first examine the limitations of conventional localization supervision and then analyze how spatial biases and target multiplicity may contribute to shortcut behaviors. We also discuss the potential influence of model design.

\subsection{Limitations of Localization Supervision.}
Conventional CVOGL methods are trained by minimizing the localization loss under complete input conditions:
\begin{equation}
\min_\theta \frac{1}{N}\sum_{i=1}^{N}\mathcal{L}_{\mathrm{loc}}\big(f_\theta(R_i,Q_i,P_i),Y_i\big),
\label{eq:localization_objective}
\end{equation}
where $N$ denotes the number of training samples and $\mathcal{L}_{\mathrm{loc}}$ denotes the localization loss. Although the query image, point prompt, and satellite reference image are all provided during training, this objective only supervises the agreement between the predicted and ground-truth target locations. It does not explicitly constrain how the prediction depends on the query image and point prompt. Consequently, models may achieve low localization loss by exploiting predictive cues from incomplete input information. Such supervision provides opportunities for task-level reasoning shortcuts when alternative cues are sufficient to localize the original target.

\subsection{Spatial Bias in Training Data.}
We first visualize the spatial distributions of target annotations in the training sets of the four datasets. As shown in Fig.~\ref{fig:training_target_spatial_distribution}, all four datasets exhibit varying degrees and patterns of spatial bias. CVOGL exhibits a central bias, with 52.91\% of target centres located within the central 25\% of the satellite image area. VIGOR-Building exhibits an uneven spatial distribution with relatively low target density at the image centre. CMLocation V1 exhibits a concentrated ring-shaped distribution around the image centre, whereas CMLocation V2 shows a broader spatial distribution with higher target density away from the centre. CMA-Loc ground exhibits the strongest central bias, with 90.05\% of target centres located within the central 25\% of the image area, while CMA-Loc drone exhibits a more dispersed ring-shaped distribution with low target density at the image centre. These spatial biases may provide alternative localization cues that models can exploit without fully relying on the query image and point prompt.

\begin{figure}[t]
    \centering
    \includegraphics[width=\linewidth]{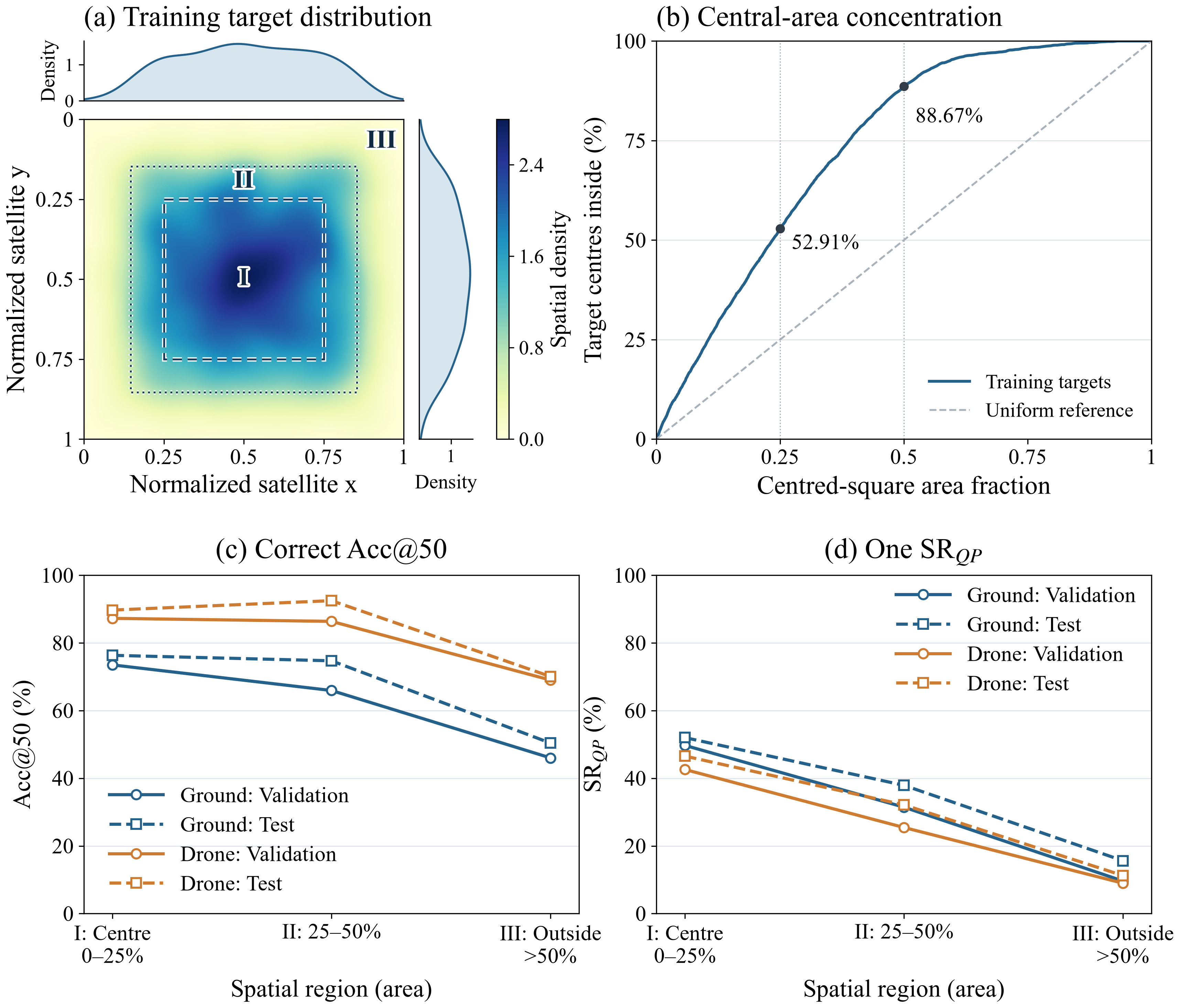}
    \caption{Spatial bias and shortcut retention on CVOGL.
    (a) Training target-centre density and marginal distributions.
    (b) Fraction of training targets enclosed by centred squares of increasing area.
    The central 25\% and 50\% area boundaries define regions I--III.
    (c) Regional Acc@50 under complete inputs and
    (d) $\mathrm{SR}_{QP}$ under the one protocol for the jointly trained GAGeo baseline.}
    \label{fig:cvogl_spatial_bias_retention}
\end{figure}

\noindent\textbf{Potential Role of Spatial Bias on CVOGL.}
To examine the relationship between spatial bias and shortcut severity, we conduct a regional evaluation on CVOGL using the jointly trained GAGeo baseline. As shown in Fig.~\ref{fig:cvogl_spatial_bias_retention}, 52.91\% and 88.67\% of training target centres fall within the central 25\% and 50\% of the satellite image area, respectively. Accordingly, we partition the satellite image into three non-overlapping spatial regions (I--III), which account for 25\%, 25\%, and 50\% of the image area and contain 52.91\%, 35.76\%, and 11.33\% of the training target centres, respectively. The regional Acc@50 and $\mathrm{SR}_{QP}$ are reported in Fig.~\ref{fig:cvogl_spatial_bias_retention} and Table~\ref{tab:gageo_joint_cvogl_spatial}.

Across both viewing scenarios and evaluation splits, $\mathrm{SR}_{QP}$ consistently decreases from the central to the peripheral regions. To examine whether this spatial variation can be attributed to differences in localization difficulty, we first compare localization accuracy across the three regions under the \textsc{Correct} condition. From region I to region II, Acc@50 decreases by 7.57 and 1.62 percentage points on the validation and test splits of the Ground-to-Satellite task, respectively. For the Drone-to-Satellite task, Acc@50 decreases by 0.89 percentage points on the validation split and increases by 2.79 percentage points on the test split. In contrast, from region II to region III, Acc@50 decreases substantially across both tasks and evaluation splits, with reductions ranging from 17.35 to 24.33 percentage points. These results indicate that localization performance is generally more comparable between regions I and II than between regions II and III.

Based on these observations, we focus on comparing shortcut retention between regions I and II, which cover equal satellite-image areas but differ in training-target density. Despite their generally comparable localization performance, region I consistently exhibits higher $\mathrm{SR}_{QP}$ than region II across both tasks and evaluation splits, with differences ranging from 14.10 to 18.26 percentage points. Notably, on the test split of the Drone-to-Satellite task, Acc@50 increases from 89.71\% to 92.50\%, while $\mathrm{SR}_{QP}$ decreases from 46.56\% to 32.13\%.

These results indicate that higher shortcut retention is associated with a higher spatial density of training targets, even when localization performance is generally comparable. This observation supports the hypothesis that the spatial concentration of training targets may provide location priors that enable models to correctly localize some targets even when the original target-specifying information is replaced.

\begin{table}[t]
\caption{Localization accuracy and shortcut retention by target location for GAGeo on CMA-Loc Ground. All values are percentages.}
\label{tab:gageo_cmaloc_spatial_bias}
\centering
\scriptsize
\setlength{\tabcolsep}{3.5pt}
\renewcommand{\arraystretch}{1.15}
\begin{tabular}{llcccc}
\toprule
Split & Target location & Acc@50$\uparrow$ &
$\mathrm{SR}_{QP}\downarrow$ &
$\mathrm{SR}_{P}\downarrow$ &
$\mathrm{SR}_{Q}\downarrow$ \\
\midrule
\multirow{2}{*}{Seen}
& Central    & 84.60 & 50.85 & 68.26 & 47.86 \\
& Peripheral & 71.34 & 12.89 & 56.36 & 13.55 \\
\midrule
\multirow{2}{*}{Unseen}
& Central    & 76.66 & 38.44 & 68.55 & 37.32 \\
& Peripheral & 63.93 &  4.74 & 64.37 &  6.57 \\
\bottomrule
\end{tabular}
\end{table}

\noindent\textbf{Potential Role of Spatial Bias on CMA-Loc Ground.}
To further investigate the relationship between spatial bias and task-level reasoning shortcuts, we extend the spatial analysis of GAGeo from CVOGL to CMA-Loc Ground, whose training annotations exhibit a more pronounced central bias. Consistent with the spatial region definition used in the CVOGL analysis, we progressively enlarge a centred square in the satellite image from 5\% to 100\% of the image area in increments of 5 percentage points. At each area level, we evaluate all targets whose ground-truth bounding-box centres lie within the square.

\begin{figure*}[t]
    \centering
    \includegraphics[width=\linewidth]{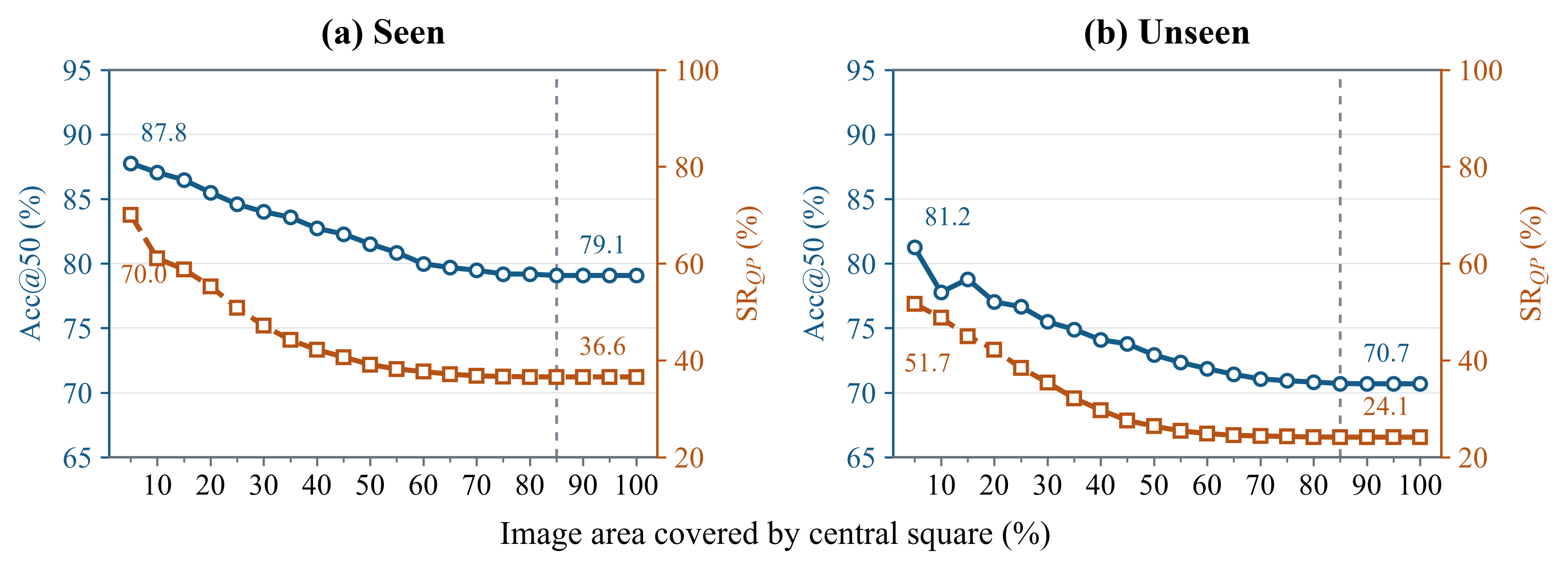}
    \caption{Localization accuracy and shortcut retention of GAGeo on CMA-Loc Ground for different central-square areas. At each area, we include all targets whose ground-truth box centers lie within the square. The left axis shows Acc@50 under Correct, and the right axis shows $\mathrm{SR}_{QP}$ under One-QP. Panels (a) and (b) show the Seen and Unseen splits, respectively. The dashed vertical line marks 85\% image coverage, which includes 100\% of Seen targets and 99.91\% of Unseen targets.}
    \label{fig:gageo_cmaloc_square_area_sweep}
\end{figure*}

As shown in Fig.~\ref{fig:gageo_cmaloc_square_area_sweep}, as the central square expands, the evaluation region gradually incorporates peripheral areas with a relatively low density of training targets. On the Seen and Unseen splits, Acc@50 under the \textsc{Correct} condition decreases from 87.8\% and 81.2\% to 79.1\% and 70.7\%, respectively, corresponding to reductions of 8.7 and 10.5 percentage points. In contrast, $\mathrm{SR}_{QP}$ decreases from 70.0\% and 51.7\% to 36.6\% and 24.1\%, respectively, corresponding to substantially larger reductions of 33.4 and 27.6 percentage points. These results indicate that shortcut retention is more sensitive to changes in spatial coverage than conventional localization accuracy in this analysis. The vertical dashed lines mark 85\% image-area coverage, at which the central square already contains 100\% and 99.91\% of the evaluated targets on the Seen and Unseen splits, respectively. The limited number of additional targets beyond this area explains why both metrics remain nearly unchanged towards the end of the curves.

To further examine whether this spatial dependence differs across shortcut categories, we divide the evaluation samples into central and peripheral groups based on their ground-truth target centres, with the central region covering 25\% of the satellite image area. As shown in Table~\ref{tab:gageo_cmaloc_spatial_bias}, from the central to the peripheral region, $\mathrm{SR}_{QP}$ decreases by 37.96 and 33.70 percentage points on the Seen and Unseen splits, respectively, while Acc@50 decreases by 13.26 and 12.73 percentage points. Similar reductions are observed for $\mathrm{SR}_{Q}$. Notably, compared with $\mathrm{SR}_{QP}$ and $\mathrm{SR}_{Q}$, $\mathrm{SR}_{P}$ exhibits substantially smaller reductions and remains relatively high even in the peripheral region. These results suggest that spatial bias may be more closely associated with query-image and joint-input shortcuts than with point-prompt shortcuts.

One plausible explanation is that the higher concentration of training targets near the image centre provides stronger spatial priors, which may support correct localization even when the original target-specifying information is replaced. Together with the observations on CVOGL, these findings provide further evidence supporting the hypothesis that spatial biases in training annotations may contribute to the emergence of task-level reasoning shortcuts. However, spatial location may also be associated with other factors, such as target size, category, and scene complexity, making it difficult to isolate the causal contribution of spatial bias.

\subsection{Number of Annotated Targets.}
The number of annotated targets associated with each cross-view image pair may also influence shortcut behaviors. In single-target scenarios, the localization objective can be satisfied by correctly predicting the only annotated target, even without fully utilizing the point prompt. In contrast, when the same satellite reference image $R$ and query image $Q$ are associated with multiple annotated targets, different point prompts correspond to different localization supervision. Ignoring the point prompt would lead to identical predictions for different targets, making it more difficult to minimize the localization loss across these samples. Therefore, multi-target annotations may impose stronger constraints on the model's dependence on the point prompt, thereby reducing opportunities for task-level reasoning shortcuts.

\begin{figure*}[t]
    \centering
    \includegraphics[width=\linewidth]{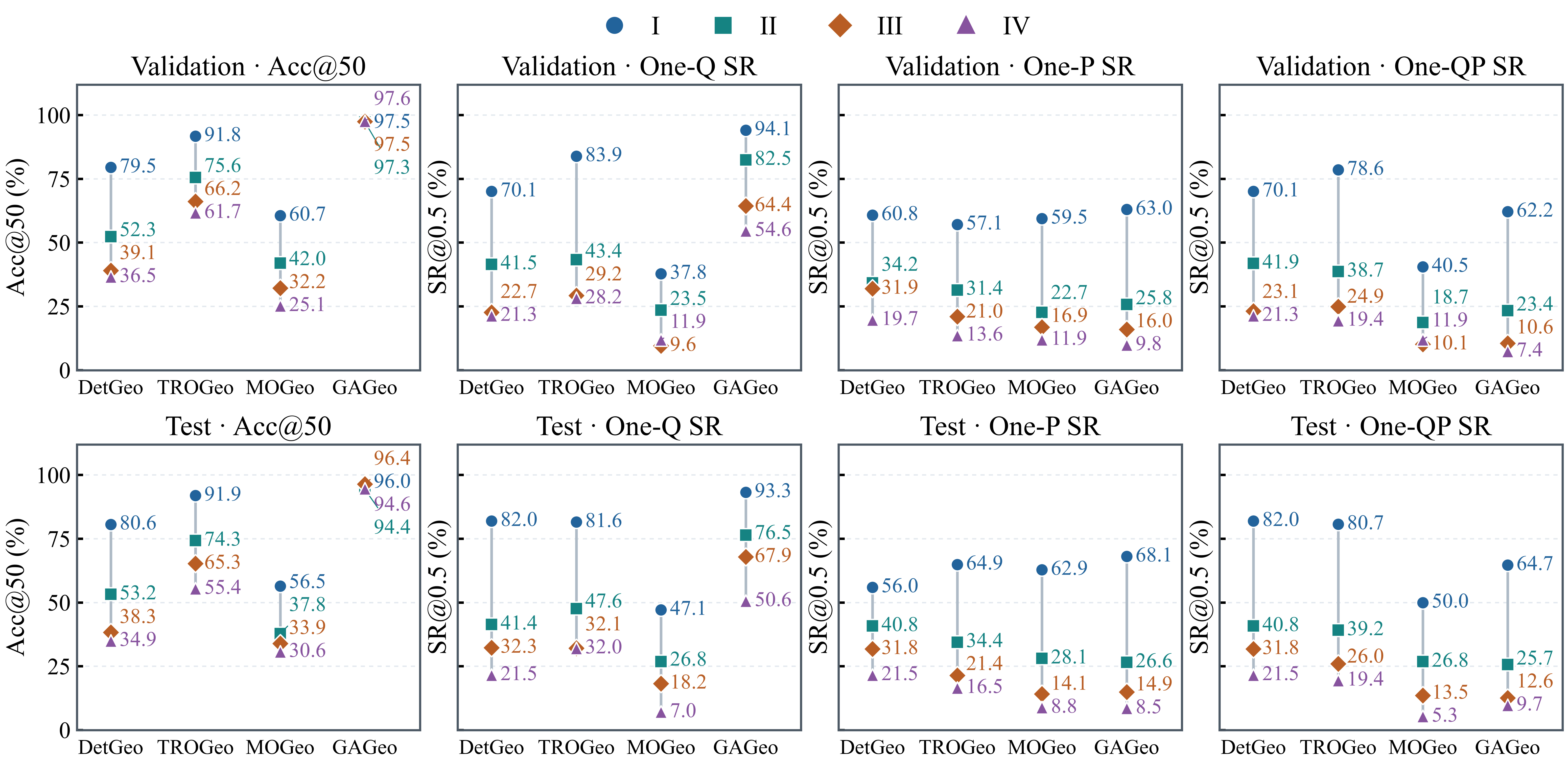}
    \caption{Localization accuracy and shortcut retention by query-image target count on VIGOR-Building. All methods use their original checkpoints without negative-sample training. The top and bottom rows correspond to validation and test results, respectively. Columns report Acc@50 under complete inputs and shortcut retention under the three interventions of the one protocol. Groups I--IV denote $K=1$, $2\leq K\leq3$, $4\leq K\leq5$, and $K\geq6$, respectively, where $K$ denotes the number of distinct annotated targets in each query image.}
    \label{fig:vigor_target_count_groups_one_sr}
\end{figure*}

To test this hypothesis, we conduct a grouped evaluation of DetGeo, TROGeo, MOGeo, and GAGeo on the VIGOR-Building validation and test sets. Based on the number of distinct annotated targets $K$ in each query image, we divide the samples into four groups: $K=1$, $2\leq K\leq3$, $4\leq K\leq5$, and $K\geq6$. All methods are evaluated using their original checkpoints and the standardized one protocol.

As shown in Fig.~\ref{fig:vigor_target_count_groups_one_sr}, shortcut retention generally decreases as the number of annotated targets increases across the four methods. Notably, GAGeo exhibits high and relatively stable localization accuracy, while its $\mathrm{SR}_{P}$ decreases from 63.0\% to 9.8\% on the validation set and from 68.1\% to 8.5\% on the test set. These observations suggest a potential association between the number of annotated targets and shortcut severity.

The most pronounced reduction in shortcut retention occurs when transitioning from single-target to multi-target scenarios, while subsequent reductions become progressively smaller. For example, GAGeo exhibits $\mathrm{SR}_{QP}$ values of 64.7\%, 25.7\%, 12.6\%, and 9.7\% across the four groups on the test set. These findings suggest that a limited number of annotated targets may be one of the factors contributing to task-level reasoning shortcuts. They also suggest that increasing target multiplicity may help mitigate such shortcuts, but does not guarantee their complete elimination.

\noindent\textbf{Discussion.} In summary, our analyses suggest that task-level reasoning shortcuts may arise from the interaction between localization supervision and dataset characteristics. From the supervision perspective, conventional localization objectives constrain the correctness of predicted target locations but do not explicitly constrain model dependence on the query image and point prompt. From the data perspective, spatial biases in training annotations may provide alternative localization cues, while a limited number of annotated targets may reduce the necessity of distinguishing different targets through the point prompt. Under these conditions, models may achieve low localization loss without fully utilizing the inputs required by the task. Overall, our analyses suggest that the emergence of task-level reasoning shortcuts may be associated with both insufficient constraints on input dependencies in conventional localization objectives and dataset characteristics, particularly spatial biases and limited target multiplicity.

\section{Mitigating Task-Level Reasoning Shortcuts}
\label{sec:mitigation}

As discussed in Section~\ref{sec:shortcut-analysis}, limitations in localization supervision and dataset characteristics may contribute to task-level reasoning shortcuts. Existing CVOGL methods typically minimize the localization loss under complete inputs $(R,Q,P)$ without explicitly constraining the differences between predictions under complete and incomplete inputs, such as $(R,Q)$, $(R,P)$, or $(R)$. Consequently, models may correctly localize the original target without sufficiently exploiting the query image or point prompt. To address this limitation of existing supervision, we propose Factual--Counterfactual Differential Learning (FCDL), which explicitly supervises the difference in localization confidence between factual and counterfactual inputs to strengthen model dependence on the query image and point prompt.

\subsection{Factual--Counterfactual Construction.}
Given a mini-batch $\mathcal{B}=\{(R_i,Q_i,P_i,Y_i)\}_{i=1}^{N}$, where $N$ denotes the batch size, we construct a factual--counterfactual input pair for each training sample by keeping the satellite reference fixed and jointly replacing the query image and point prompt:
\begin{equation}
X_i^{+}=(R_i,Q_i,P_i),\qquad
X_i^{-}=(R_i,Q_{\pi(i)},P_{\pi(i)}),
\label{eq:fcdl_pairs}
\end{equation}
where $X_i^{+}$ and $X_i^{-}$ denote the factual and counterfactual inputs of sample $i$, respectively, and $\pi$ denotes a within-batch permutation satisfying $\pi(i)\neq i$ for all $i$. This construction preserves the correspondence between each replacement query image and its associated point prompt while altering their association with the original satellite reference.

\subsection{Differential Confidence Learning.} To distinguish factual and counterfactual responses, we compute the differential confidence at each spatial location $u\in\Omega$ as
\begin{equation}
D_{i,u}=Z_{i,u}^{+}-Z_{i,u}^{-},\qquad q_{i,u}=\sigma(D_{i,u}),
\label{eq:fcdl_difference}
\end{equation}
where $\Omega$ denotes the spatial prediction grid and $\sigma$ is the sigmoid function. A larger $q_{i,u}$ indicates a higher factual confidence relative to the counterfactual confidence at location $u$. Let $Y_i$ denote the ground-truth bounding box of the target in the satellite reference image. The mapping $\mathcal{T}$ projects $Y_i$ from image coordinates onto the prediction grid $\Omega$ and assigns a confidence target $T_{i,u}$ to each grid location $u$ based on the projected box. This yields the target confidence map $T_i=\mathcal{T}(Y_i)\in[0,1]^{H\times W}$. We use this map to supervise the differential responses:
\begin{equation}
\mathcal{L}_{\mathrm{diff}}=\frac{1}{N|\Omega|}\sum_{i=1}^{N}\sum_{u\in\Omega}\ell_{\mathrm{BCE}}(D_{i,u},T_{i,u}),
\label{eq:fcdl_diff_loss}
\end{equation}
This objective encourages the factual response to exceed the counterfactual response at target-positive locations. In this way, FCDL explicitly supervises the relative localization responses under different input specifications.

\subsection{Overall Training Objective.}
To preserve the original localization supervision while introducing differential supervision, we formulate the overall training objective as
\begin{equation}
\mathcal{L}=\mathcal{L}_{\mathrm{orig}}+\lambda\mathcal{L}_{\mathrm{diff}},
\label{eq:fcdl_total_loss}
\end{equation}
where $\mathcal{L}_{\mathrm{orig}}$ denotes the original localization loss evaluated on factual inputs, $\mathcal{L}_{\mathrm{diff}}$ denotes the differential confidence loss, and $\lambda$ is a weighting coefficient balancing the two objectives, set to $1$ by default. The counterfactual branch is used only during training. Therefore, FCDL preserves the original inference procedure without introducing additional model parameters or inference overhead.

\section{Experiments}
\label{sec:experiments}

\subsection{Datasets and Experimental Settings.}
We evaluate the effectiveness of FCDL on three benchmark datasets: CVOGL, CMLocation (V1 and V2), and VIGOR-Building. To assess its applicability across different architectures, we select five representative methods: DetGeo~\cite{sun2023cross}, HALO~\cite{zhang2025halo}, TROGeo~\cite{zhang2025breaking}, MOGeo~\cite{lv2026MOgeo}, and MoPT~\cite{zhang2026mopuav}. All models are implemented in PyTorch, with experiments conducted on NVIDIA V100 GPUs.

For each method, we compare two training settings: conventional training (Original) and training with the proposed FCDL (+FCDL). The former follows the original training protocol using only matched inputs $(R,Q,P)$, while the latter additionally introduces negative samples and the proposed differential learning objective. For +FCDL, each model is trained for 40 epochs with an initial learning rate of $1\times10^{-4}$, reduced by a factor of 10 every 15 epochs, while retaining its original optimizer. Both settings are evaluated using the standardized one diagnostic protocol.

  \newcommand{\MitAccHead}{Acc@50$\uparrow$}
\newcommand{\MitSRHead}[1]{$\mathrm{SR}_{#1}\mkern-2mu\mathord{\downarrow}$}

\begin{table*}[t]
\caption{Comparison of localization accuracy (Acc@50, \%) and shortcut retention (SR, \%) before and after FCDL training on CVOGL under the standardized one protocol. Shaded rows indicate FCDL training, and bold values denote better results within each method. Higher Acc@50 and lower SR are preferred. Unless otherwise specified, these conventions apply to all subsequent FCDL comparison tables.}
\label{tab:cvogl_ones_shortcut_mitigation}
\centering
\scriptsize
\setlength{\tabcolsep}{1.5pt}
\renewcommand{\arraystretch}{1.15}
\resizebox{\textwidth}{!}{%
\begin{tabular}{ll*{4}{cccc}}
\toprule
\multirow{3}{*}{Method} & \multirow{3}{*}{Training} & \multicolumn{8}{c}{Ground $\rightarrow$ Satellite} & \multicolumn{8}{c}{Drone $\rightarrow$ Satellite}\\
\cmidrule(lr){3-10}\cmidrule(lr){11-18}
& & \multicolumn{4}{c}{Validation} & \multicolumn{4}{c}{Test} & \multicolumn{4}{c}{Validation} & \multicolumn{4}{c}{Test}\\
\cmidrule(lr){3-6}\cmidrule(lr){7-10}\cmidrule(lr){11-14}\cmidrule(lr){15-18}
& & \MitAccHead & \MitSRHead{QP} & \MitSRHead{P} & \MitSRHead{Q} & \MitAccHead & \MitSRHead{QP} & \MitSRHead{P} & \MitSRHead{Q} & \MitAccHead & \MitSRHead{QP} & \MitSRHead{P} & \MitSRHead{Q} & \MitAccHead & \MitSRHead{QP} & \MitSRHead{P} & \MitSRHead{Q}\\
\midrule
DetGeo~\cite{sun2023cross} & Original & 43.01 & 76.32 & 92.95 & 76.57 & 42.96 & 84.21 & 94.50 & 84.69 & \textbf{54.39} & 50.20 & 77.49 & 46.61 & 52.93 & 49.13 & 83.11 & 43.50\\
\rowcolor{fcdlbg}
& +FCDL & \textbf{43.45} & \textbf{50.87} & \textbf{91.77} & \textbf{53.37} & \textbf{43.78} & \textbf{52.35} & \textbf{92.02} & \textbf{53.52} & 53.20 & \textbf{26.27} & \textbf{71.08} & \textbf{20.57} & \textbf{55.70} & \textbf{21.77} & \textbf{73.25} & \textbf{13.65}\\
\addlinespace[2pt]
HALO~\cite{zhang2025halo} & Original & \textbf{46.91} & 79.68 & 81.06 & 69.28 & \textbf{49.85} & 78.35 & 83.51 & 70.31 & \textbf{64.46} & 48.40 & 44.87 & 51.76 & \textbf{63.31} & 47.73 & 48.21 & 51.79\\
\rowcolor{fcdlbg}
& +FCDL & 44.31 & \textbf{62.35} & \textbf{57.95} & \textbf{60.88} & 46.66 & \textbf{59.47} & \textbf{60.13} & \textbf{59.91} & 60.46 & \textbf{36.38} & \textbf{31.36} & \textbf{30.11} & 62.08 & \textbf{29.64} & \textbf{34.27} & \textbf{24.50}\\
\addlinespace[2pt]
TROGeo~\cite{zhang2025breaking} & Original & 46.05 & 86.82 & 98.35 & 86.59 & 47.07 & 92.14 & 98.91 & 92.14 & 66.20 & 53.03 & 81.01 & 52.54 & 67.42 & 45.27 & 82.32 & 47.10\\
\rowcolor{fcdlbg}
& +FCDL & \textbf{49.40} & \textbf{38.16} & \textbf{82.89} & \textbf{38.60} & \textbf{48.61} & \textbf{32.56} & \textbf{82.66} & \textbf{34.88} & \textbf{69.45} & \textbf{13.57} & \textbf{66.77} & \textbf{12.64} & \textbf{70.40} & \textbf{11.97} & \textbf{66.57} & \textbf{13.14}\\
\addlinespace[2pt]
MoPT~\cite{zhang2026mopuav} & Original & \textbf{30.77} & 99.65 & 100.00 & 99.65 & \textbf{32.68} & 100.00 & 99.69 & 100.00 & \textbf{34.24} & 100.00 & 99.68 & 100.00 & \textbf{33.09} & 100.00 & 100.00 & 100.00\\
\rowcolor{fcdlbg}
& +FCDL & 29.14 & \textbf{86.25} & \textbf{95.91} & \textbf{88.85} & 29.91 & \textbf{83.51} & \textbf{95.19} & \textbf{85.91} & 30.99 & \textbf{81.82} & \textbf{99.65} & \textbf{82.52} & 32.27 & \textbf{79.30} & \textbf{99.36} & \textbf{78.66}\\
\bottomrule
\end{tabular}%
}
\end{table*}

\begin{table*}[t]
\caption{Comparison of localization accuracy (Acc@50, \%) and shortcut retention (SR, \%) before and after FCDL training on CMLocation V1 and V2 under the standardized one protocol.}
\label{tab:cmlocation_ones_shortcut_mitigation}
\centering
\scriptsize
\setlength{\tabcolsep}{1.5pt}
\renewcommand{\arraystretch}{1.15}
\resizebox{\textwidth}{!}{%
\begin{tabular}{ll*{4}{cccc}}
\toprule
\multirow{3}{*}{Method} & \multirow{3}{*}{Training} & \multicolumn{8}{c}{CMLocation V1} & \multicolumn{8}{c}{CMLocation V2}\\
\cmidrule(lr){3-10}\cmidrule(lr){11-18}
& & \multicolumn{4}{c}{Validation} & \multicolumn{4}{c}{Test} & \multicolumn{4}{c}{Validation} & \multicolumn{4}{c}{Test}\\
\cmidrule(lr){3-6}\cmidrule(lr){7-10}\cmidrule(lr){11-14}\cmidrule(lr){15-18}
& & \MitAccHead & \MitSRHead{QP} & \MitSRHead{P} & \MitSRHead{Q} & \MitAccHead & \MitSRHead{QP} & \MitSRHead{P} & \MitSRHead{Q} & \MitAccHead & \MitSRHead{QP} & \MitSRHead{P} & \MitSRHead{Q} & \MitAccHead & \MitSRHead{QP} & \MitSRHead{P} & \MitSRHead{Q}\\
\midrule
MOGeo~\cite{lv2026MOgeo} & Original & 62.58 & 16.93 & 31.69 & 39.05 & 62.92 & 16.73 & 32.12 & 39.07 & 37.40 & 44.05 & 61.50 & 41.43 & 36.63 & 44.59 & 60.54 & 41.11\\
\rowcolor{fcdlbg}
& +FCDL & \textbf{64.77} & \textbf{0.41} & \textbf{23.18} & \textbf{22.38} & \textbf{63.34} & \textbf{0.14} & \textbf{23.50} & \textbf{21.93} & \textbf{40.07} & \textbf{0.00} & \textbf{51.75} & \textbf{0.38} & \textbf{38.89} & \textbf{0.00} & \textbf{51.00} & \textbf{0.44}\\
\addlinespace[2pt]
TROGeo~\cite{zhang2025breaking} & Original & 31.73 & 97.04 & 99.76 & 96.98 & 31.27 & 97.96 & 99.83 & 97.96 & 33.04 & 96.92 & 99.71 & 96.98 & 32.17 & 96.36 & 99.63 & 96.36\\
\rowcolor{fcdlbg}
& +FCDL & \textbf{76.10} & \textbf{14.66} & \textbf{18.87} & \textbf{10.82} & \textbf{75.57} & \textbf{14.77} & \textbf{19.77} & \textbf{11.56} & \textbf{51.66} & \textbf{36.38} & \textbf{37.05} & \textbf{14.83} & \textbf{51.09} & \textbf{36.73} & \textbf{36.73} & \textbf{14.94}\\
\bottomrule
\end{tabular}%
}
\end{table*}

\begin{table}[t]
\caption{Comparison of localization accuracy (Acc@50, \%) and shortcut retention (SR, \%) before and after FCDL training on VIGOR-Building under the standardized one protocol.}
\label{tab:vigorbuilding_ones_shortcut_mitigation}
\centering
\scriptsize
\setlength{\tabcolsep}{1.5pt}
\renewcommand{\arraystretch}{1.15}
\resizebox{\columnwidth}{!}{%
\begin{tabular}{ll*{2}{cccc}}
\toprule
\multirow{3}{*}{Method} & \multirow{3}{*}{Training} & \multicolumn{8}{c}{Ground $\rightarrow$ Satellite}\\
\cmidrule(lr){3-10}
& & \multicolumn{4}{c}{Validation} & \multicolumn{4}{c}{Test}\\
\cmidrule(lr){3-6}\cmidrule(lr){7-10}
& & \MitAccHead & \MitSRHead{QP} & \MitSRHead{P} & \MitSRHead{Q} & \MitAccHead & \MitSRHead{QP} & \MitSRHead{P} & \MitSRHead{Q}\\
\midrule
DetGeo~\cite{sun2023cross} & Original & 47.71 & 38.14 & 35.95 & 37.85 & 48.01 & 42.44 & 38.66 & 42.88\\
\rowcolor{fcdlbg}
& +FCDL & \textbf{53.40} & \textbf{18.08} & \textbf{29.39} & \textbf{31.99} & \textbf{53.24} & \textbf{19.53} & \textbf{29.23} & \textbf{30.28}\\
\addlinespace[2pt]
TROGeo~\cite{zhang2025breaking} & Original & 71.74 & 36.21 & 28.75 & 41.24 & 70.20 & 37.57 & 31.81 & 44.83\\
\rowcolor{fcdlbg}
& +FCDL & \textbf{74.17} & \textbf{16.29} & \textbf{13.76} & \textbf{15.26} & \textbf{73.62} & \textbf{19.34} & \textbf{15.17} & \textbf{16.02}\\
\addlinespace[2pt]
MOGeo~\cite{lv2026MOgeo} & Original & 37.85 & 18.35 & 24.95 & 20.00 & 37.12 & 23.31 & 26.13 & 24.62\\
\rowcolor{fcdlbg}
& +FCDL & \textbf{42.43} & \textbf{16.20} & \textbf{16.37} & \textbf{15.06} & \textbf{39.85} & \textbf{21.89} & \textbf{18.04} & \textbf{21.72}\\
\bottomrule
\end{tabular}%
}
\end{table}

\begin{figure*}[t]
    \centering
    \includegraphics[width=\linewidth]{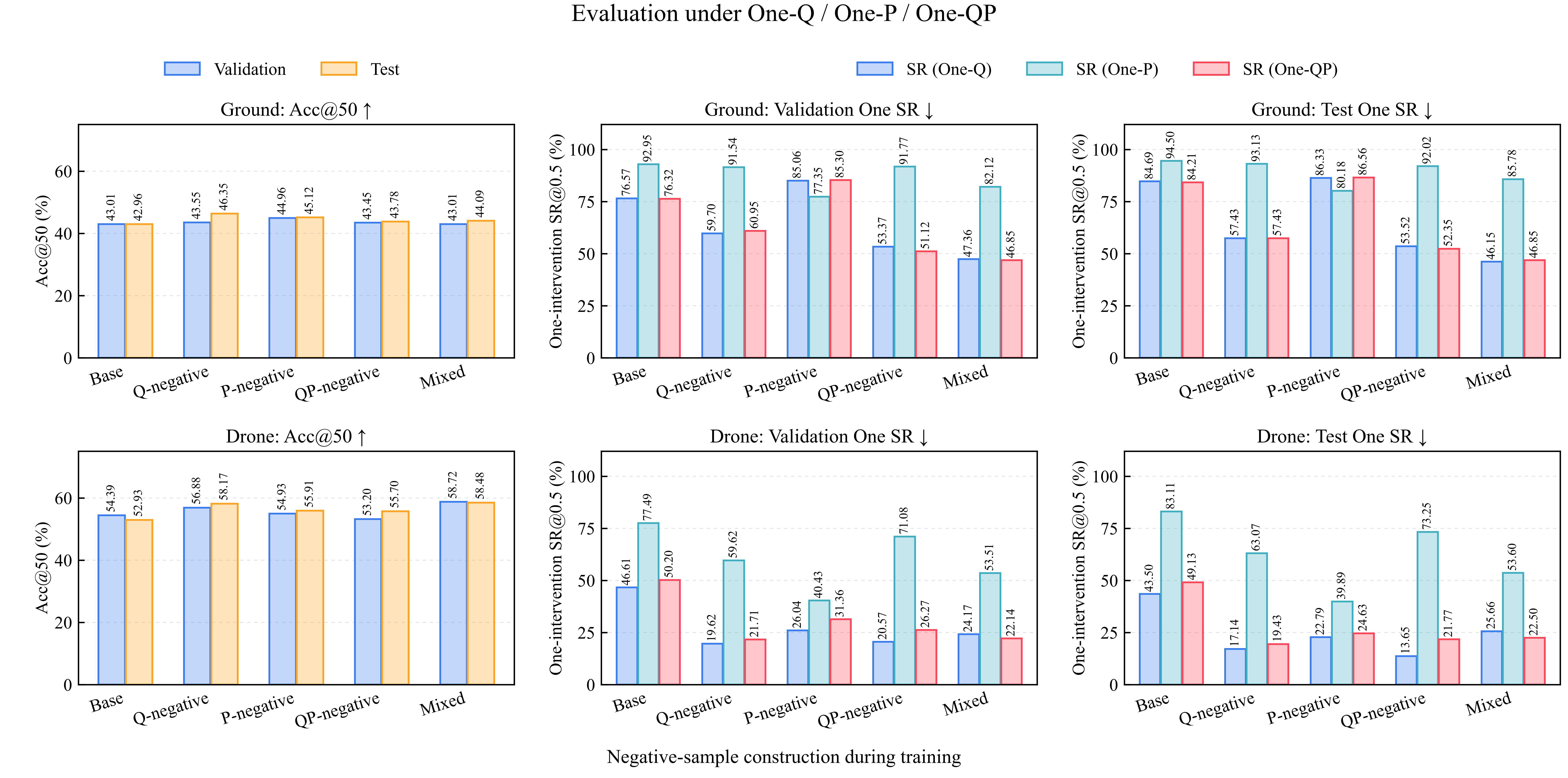}
    \caption{Effects of different negative-sample construction strategies on the localization accuracy and shortcut retention of DetGeo on CVOGL. The top and bottom rows correspond to ground-to-satellite and drone-to-satellite localization, respectively. The left column reports Acc@50 on the validation and test sets, while the middle and right columns report shortcut retention (SR) under One-Q, One-P, and One-QP on the validation and test sets, respectively. During training, Base uses no negative samples; Q-negative, P-negative, and QP-negative construct negative samples by mismatching the query image, the point prompt, and both, respectively; Mixed selects among these three construction strategies with equal probability. During evaluation, following the one protocol, One-Q and One-P replace the normalized query image tensor and the point-prompt encoding matrix with an all-ones tensor and an all-ones matrix, respectively, while One-QP applies both replacements simultaneously.}
    \label{fig:negative_sampling_strategy_comparison}
\end{figure*}

\begin{figure*}
    \centering
    \includegraphics[width=\linewidth]{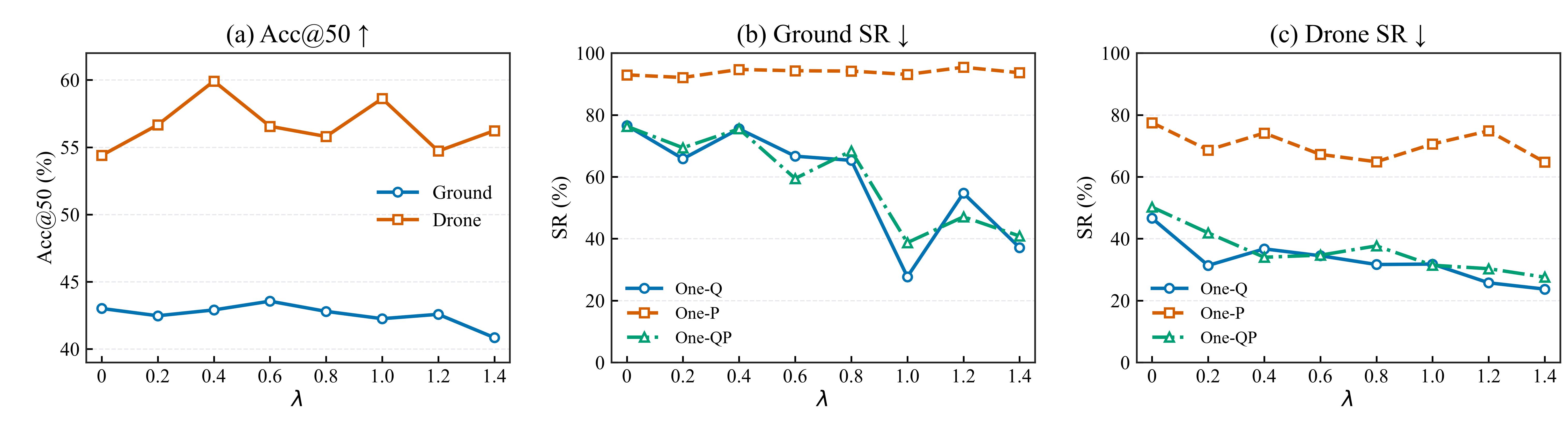}
    \caption{Sensitivity analysis of the negative-sample loss weight $\lambda$ for DetGeo on the CVOGL validation set. Ground and Drone denote ground-to-satellite and drone-to-satellite localization, respectively. (a) Localization accuracy (Acc@50) under the \textsc{Correct} condition for both tasks. (b) Shortcut retention rates (SR-Q, SR-P, and SR-QP) under the ONE protocol for Ground. (c) Corresponding shortcut retention rates for Drone. Higher Acc@50 indicates better localization performance, whereas lower SR indicates reduced shortcut retention under the ONE protocol.}
    \label{fig:negative_loss_weight_sensitivity_validation}
\end{figure*}

\subsection{Cross-Dataset and Cross-Method Evaluation of FCDL.}
Tables~\ref{tab:cvogl_ones_shortcut_mitigation}, \ref{tab:cmlocation_ones_shortcut_mitigation}, and \ref{tab:vigorbuilding_ones_shortcut_mitigation} report the mitigation results across three benchmark datasets. Overall, FCDL reduces shortcut retention across all evaluated methods and intervention conditions, although the improvement magnitude varies substantially.

On CVOGL, TROGeo exhibits particularly pronounced improvements, with $\mathrm{SR}_{QP}$ decreasing from 92.14\% to 32.56\% on the Ground-to-Satellite test set and from 45.27\% to 11.97\% on the Drone-to-Satellite test set. Meanwhile, Acc@50 increases from 47.07\% to 48.61\% and from 67.42\% to 70.40\%, respectively. DetGeo also achieves substantial reductions in shortcut retention while maintaining comparable localization accuracy. For HALO and MoPT, FCDL consistently reduces SR but at the cost of modest decreases in Acc@50, indicating that shortcut mitigation and localization accuracy do not always improve simultaneously.

More substantial improvements are observed on CMLocation, particularly for TROGeo. On the V1 test set, its Acc@50 increases from 31.27\% to 75.57\%, while $\mathrm{SR}_{QP}$ decreases from 97.96\% to 14.77\%. Similar improvements are observed on V2, where Acc@50 increases from 32.17\% to 51.09\% and $\mathrm{SR}_{QP}$ decreases from 96.36\% to 36.73\%. MOGeo also benefits from FCDL, achieving $\mathrm{SR}_{QP}$ values of 0.14\% and 0.00\% on the V1 and V2 test sets, respectively, alongside improvements in localization accuracy.

On VIGOR-Building, all three evaluated methods achieve improvements in both Acc@50 and SR across validation and test sets. For instance, DetGeo's test Acc@50 increases from 48.01\% to 53.24\%, while $\mathrm{SR}_{QP}$ decreases from 42.44\% to 19.53\%. TROGeo exhibits similar improvements, whereas MOGeo shows comparatively smaller reductions in shortcut retention.

Taken together, these results demonstrate the effectiveness of FCDL across different datasets and model architectures. Nevertheless, the varying improvement magnitudes, occasional accuracy reductions, and remaining high retention under certain interventions indicate that FCDL mitigates, rather than completely eliminates, task-level reasoning shortcuts.

\subsection{Effect of Counterfactual Sample Construction.}
To investigate how counterfactual sample construction affects shortcut mitigation, we compare four strategies using DetGeo on CVOGL: Q-negative, P-negative, QP-negative, and Mixed. The first three construct counterfactual samples by mismatching the query image, point prompt, and both inputs, respectively, while Mixed randomly selects among these strategies with equal probability. Fig.~\ref{fig:negative_sampling_strategy_comparison} presents localization accuracy and shortcut retention under the different training strategies.

Different construction strategies exhibit intervention-specific mitigation effects. P-negative consistently achieves the lowest $\mathrm{SR}_{P}$ across both query viewpoints and evaluation splits. On the Drone-to-Satellite test set, it reduces $\mathrm{SR}_{P}$ from 83.11\% to 39.89\%. However, on the Ground-to-Satellite test set, although $\mathrm{SR}_{P}$ decreases from 94.50\% to 80.18\%, $\mathrm{SR}_{Q}$ and $\mathrm{SR}_{QP}$ increase from 84.69\% and 84.21\% to 86.33\% and 86.56\%, respectively.

Jointly mismatching the query image and point prompt does not necessarily ensure effective mitigation of shortcuts associated with both inputs. For example, on the Ground-to-Satellite test set, QP-negative achieves an $\mathrm{SR}_{P}$ of 92.02\%, compared with 80.18\% for P-negative. One possible explanation is that models may distinguish factual from counterfactual samples by identifying inconsistencies in only one input, without adequately exploiting both sources of target-defining information.

In contrast, Mixed exhibits more balanced mitigation effects, reducing all three SR metrics across both query viewpoints and evaluation splits. Meanwhile, it maintains or improves localization accuracy across all four settings. On the Ground-to-Satellite and Drone-to-Satellite test sets, Acc@50 increases from 42.96\% and 52.93\% to 44.09\% and 58.48\%, respectively.

These observations suggest that different counterfactual construction strategies provide complementary supervisory constraints and that combining them may help mitigate different categories of task-level reasoning shortcuts.

\subsection{Hyperparameter Analysis.}
To investigate the effect of the counterfactual loss weight $\lambda$, we conduct a sensitivity analysis using DetGeo with the Q-negative strategy on the CVOGL validation sets, varying $\lambda\in\{0,0.2,0.4,0.6,0.8,1.0,1.2,1.4\}$.

As shown in Fig.~\ref{fig:negative_loss_weight_sensitivity_validation}, for Ground-to-Satellite localization, all positive-weight settings reduce $\mathrm{SR}_{Q}$ and $\mathrm{SR}_{QP}$ relative to the original baseline, with both reaching their minimum values at $\lambda=1.0$. In contrast, $\mathrm{SR}_{P}$ remains within a narrow range of 92.09\%--95.42\%, suggesting that adjusting the loss weight alone may be insufficient to overcome the intervention-specific limitations of Q-negative supervision.

For Drone-to-Satellite localization, all positive-weight settings reduce shortcut retention under all three interventions, with the lowest SR values obtained at $\lambda=1.4$. Meanwhile, Acc@50 reaches its maximum at $\lambda=0.6$ and $\lambda=0.4$ for Ground-to-Satellite and Drone-to-Satellite localization, respectively.

These results indicate that the effects of loss weighting vary across localization tasks and intervention conditions. Moreover, maximizing localization accuracy and minimizing shortcut retention do not necessarily favor the same loss weight, highlighting the importance of jointly considering counterfactual sample construction and loss weighting.

\begin{table}[t]
\centering
\caption{Localization accuracy (\%) on the VIGOR-Building multi-target subsets.}
\label{tab:legal_target_switch_vigor}
\small
\setlength{\tabcolsep}{3pt}
\resizebox{\columnwidth}{!}{%
\begin{tabular}{llcccccc}
\toprule
& & \multicolumn{3}{c}{Validation} & \multicolumn{3}{c}{Test} \\
\cmidrule(lr){3-5}\cmidrule(lr){6-8}
Method & Training & Acc@25 & Acc@50 & Acc@75 & Acc@25 & Acc@50 & Acc@75 \\
\midrule
DetGeo & Original & 46.97 & 44.76 & \textbf{40.82} & 46.45 & 44.92 & \textbf{41.10} \\
       & +FCDL    & \textbf{53.49} & \textbf{51.14} & 39.91 & \textbf{53.32} & \textbf{50.73} & 39.19 \\
\midrule
TROGeo & Original & 73.44 & 69.88 & 59.18 & 71.05 & 68.14 & 55.77 \\
       & +FCDL    & \textbf{75.57} & \textbf{72.84} & \textbf{62.75} & \textbf{75.48} & \textbf{72.19} & \textbf{60.58} \\
\midrule
MOGeo  & Original & 38.69 & 35.74 & \textbf{27.16} & 38.04 & 35.29 & \textbf{25.29} \\
       & +FCDL    & \textbf{44.16} & \textbf{40.59} & 19.12 & \textbf{41.02} & \textbf{37.74} & 16.42 \\
\bottomrule
\end{tabular}%
}
\end{table}

\begin{table*}[t]
\centering
\caption{Localization accuracy (\%) on the CMLocation V1 and V2 multi-target subsets.}
\label{tab:legal_target_switch_cmlocation}
\small
\setlength{\tabcolsep}{3pt}
\resizebox{\textwidth}{!}{%
\begin{tabular}{llcccccccccccc}
\toprule
& & \multicolumn{6}{c}{CMLocation V1} & \multicolumn{6}{c}{CMLocation V2} \\
\cmidrule(lr){3-8}\cmidrule(lr){9-14}
& & \multicolumn{3}{c}{Validation} & \multicolumn{3}{c}{Test}
  & \multicolumn{3}{c}{Validation} & \multicolumn{3}{c}{Test} \\
\cmidrule(lr){3-5}\cmidrule(lr){6-8}
\cmidrule(lr){9-11}\cmidrule(lr){12-14}
Method & Training
& Acc@25 & Acc@50 & Acc@75 & Acc@25 & Acc@50 & Acc@75
& Acc@25 & Acc@50 & Acc@75 & Acc@25 & Acc@50 & Acc@75 \\
\midrule
TROGeo & Original
& 25.32 & 25.14 & 23.00 & 25.43 & 25.25 & 23.08
& 24.67 & 24.44 & 20.79 & 24.83 & 24.45 & 21.01 \\
& +FCDL
& \textbf{75.11} & \textbf{74.32} & \textbf{67.45}
& \textbf{74.51} & \textbf{73.72} & \textbf{67.03}
& \textbf{46.70} & \textbf{46.11} & \textbf{38.75}
& \textbf{46.75} & \textbf{45.82} & \textbf{38.85} \\
\midrule
MOGeo & Original
& 60.55 & 59.81 & 53.71 & 60.91 & 60.04 & 54.60
& 32.57 & 31.56 & 24.35 & 32.04 & 31.42 & 24.27 \\
& +FCDL
& \textbf{63.42} & \textbf{62.33} & \textbf{55.96}
& \textbf{61.79} & \textbf{60.77} & \textbf{55.83}
& \textbf{35.17} & \textbf{34.24} & \textbf{29.87}
& \textbf{34.11} & \textbf{33.35} & \textbf{29.63} \\
\bottomrule
\end{tabular}%
}
\end{table*}

\begin{figure*}
    \centering
    \includegraphics[width=\linewidth]{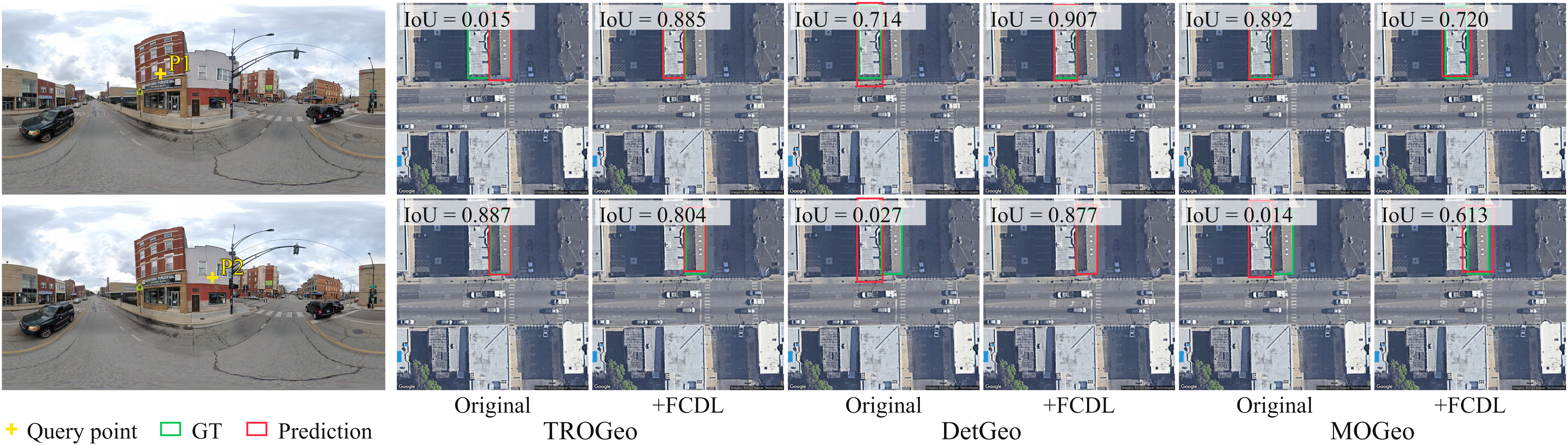}
    \caption{Qualitative comparison of TROGeo, DetGeo, and MOGeo before and after applying FCDL on VIGOR-Building. The two rows show the same query image with different query points, marked by yellow crosses. Original and +FCDL denote training without and with FCDL, respectively. Green and red boxes indicate ground-truth and predicted target locations in the satellite image, respectively, with the corresponding IoU reported in each panel. The original models tend to localize the same building despite changes in the query point, whereas the models trained with FCDL correctly switch their predicted targets in response to changes in the query point in these examples.}
    \label{fig:vigorbuilding_multi_point_comparison}
\end{figure*}

\subsection{Localization Accuracy under Valid Point Prompts.}
While the one protocol examines shortcut retention under disrupted target-defining inputs, we further evaluate localization performance under valid target specifications. Specifically, we construct multi-target subsets of the validation and test sets for VIGOR-Building, CMLocation V1, and CMLocation V2 by retaining query--satellite image pairs with at least two annotated targets. For each retained image pair, both images remain fixed, and each annotated target is evaluated using its corresponding point prompt.

Tables~\ref{tab:legal_target_switch_vigor} and \ref{tab:legal_target_switch_cmlocation} report Acc@25, Acc@50, and Acc@75 before and after FCDL training. FCDL improves Acc@25 and Acc@50 across all evaluated method--dataset combinations on both validation and test sets. The largest Acc@50 improvements are observed for TROGeo on CMLocation V1, increasing from 25.14\% to 74.32\% on validation and from 25.25\% to 73.72\% on test.

However, improvements are not consistent across all IoU thresholds. On VIGOR-Building, Acc@75 improves for TROGeo but decreases for DetGeo and MOGeo. For example, MOGeo's test Acc@50 increases from 35.29\% to 37.74\%, while Acc@75 decreases from 25.29\% to 16.42\%.

These results indicate that FCDL improves localization performance under valid target specifications in multi-target scenarios, although improvements in coarse localization do not necessarily translate into more precise bounding-box predictions.

\subsection{Qualitative Analysis of Query Sensitivity.}
To further examine the effect of FCDL on target discrimination, we conduct qualitative comparisons on VIGOR-Building, CMLocation V1, and CMLocation V2. For each scene, we keep the query image and satellite reference image fixed while varying the point prompt to specify different targets.

\begin{figure*}
    \centering
    \includegraphics[width=\linewidth]{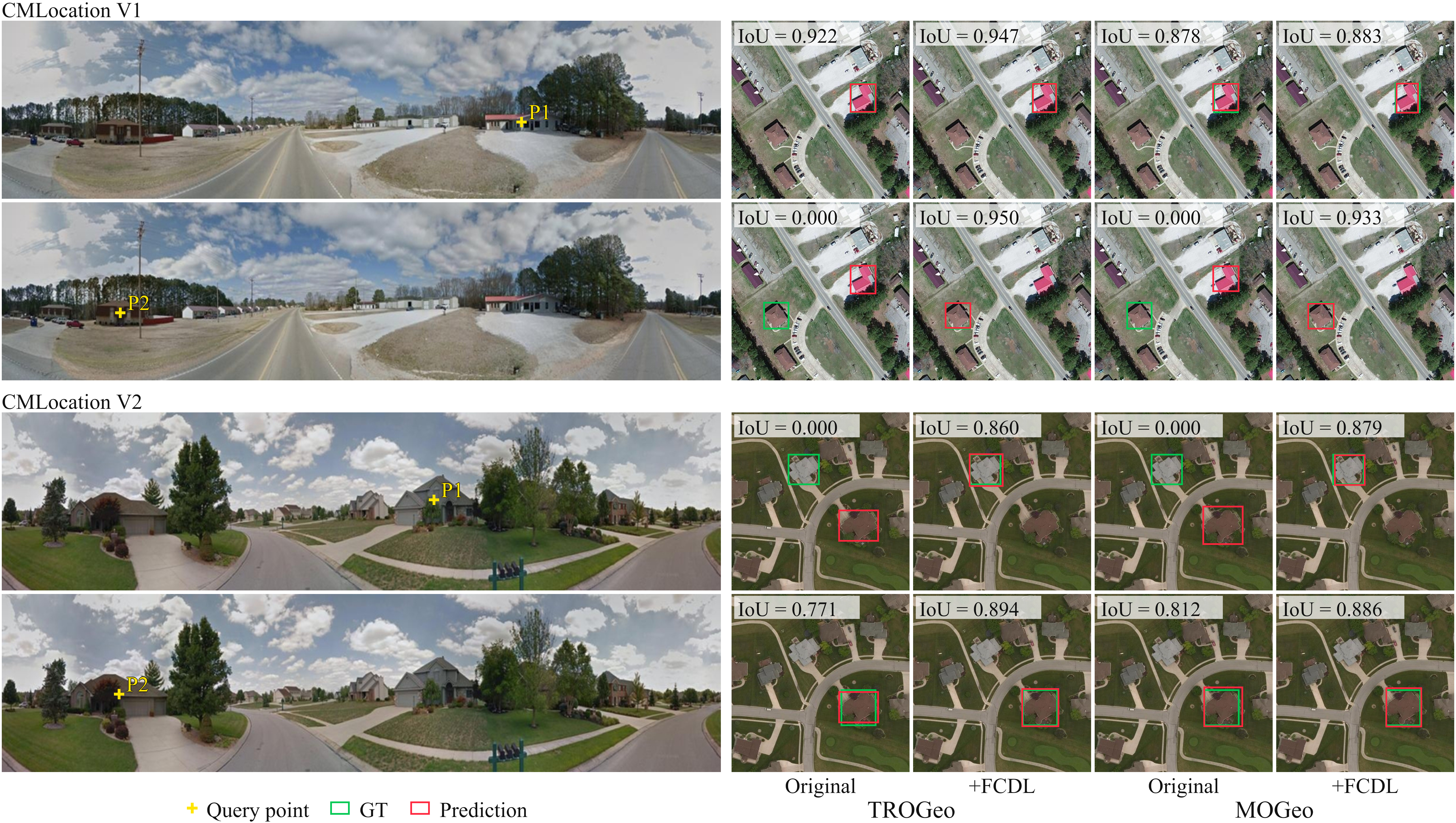}
    \caption{Qualitative comparison of TROGeo and MOGeo before and after applying FCDL on CMLocation V1 and V2, shown in the upper and lower blocks, respectively. Each block presents two different query points within the same street-view image, marked by yellow crosses. Original and +FCDL denote training without and with FCDL, respectively. Green and red boxes indicate ground-truth and predicted target locations in the satellite image, respectively, with the corresponding IoU reported in each panel. The original models tend to localize the same building despite changes in the query point, whereas the models trained with FCDL correctly switch their predicted targets in response to changes in the query point in these examples.}
    \label{fig:cmlocation_multi_point_comparison}
\end{figure*}

As shown in Fig.~\ref{fig:vigorbuilding_multi_point_comparison}, the original TROGeo, DetGeo, and MOGeo models tend to localize the same building despite changes in the point prompt. After FCDL training, all three models correctly switch their predicted targets according to the specified point prompts in the illustrated scene. Similar behaviors are observed for TROGeo and MOGeo on CMLocation V1 and V2, as shown in Fig.~\ref{fig:cmlocation_multi_point_comparison}.

These visualizations complement the quantitative results under the one protocol and valid point prompts, providing qualitative evidence that FCDL can improve model sensitivity to target-defining information and reduce the tendency to repeatedly localize the same target under different query conditions.

\section{Conclusion}
In this work, we identify a previously overlooked problem in cross-view object geo-localization (CVOGL): task-level reasoning shortcuts. We reveal that existing models can correctly localize targets even when task-required target-specifying information is disrupted, challenging the assumption that correct localization implies genuine reliance on such information. To systematically diagnose and quantify this problem, we introduce the One diagnostic protocol and the Shortcut Retention Rate (SR). Evaluations across four benchmarks reveal widespread shortcut behaviors with varying severity across models and datasets. We further investigate potential contributing factors and propose Factual--Counterfactual Differential Learning (FCDL) to mitigate these shortcuts. Our findings highlight the limitations of accuracy-centered evaluation and emphasize the importance of assessing whether correct localization genuinely depends on task-required target-specifying information.

\bibliographystyle{IEEEtran}
\bibliography{tgrs}

\vfill

\end{document}